\documentclass[lettersize,journal]{IEEEtran}
\usepackage{amsmath,amsfonts,amssymb,bm}
\usepackage{amsthm}
\usepackage{algorithmic}
\usepackage{algorithm}
\usepackage{array}
\usepackage{booktabs}
\usepackage{makecell}
\usepackage{multirow}
\usepackage[caption=false,font=footnotesize,labelfont=sf,textfont=sf]{subfig}
\usepackage{textcomp}
\usepackage{stfloats}
\usepackage{url}
\usepackage{graphicx}
\usepackage{placeins}
\usepackage{cite}
\usepackage{xcolor}
\usepackage{colortbl} 
\usepackage[table]{xcolor}
\definecolor{cohrow}{RGB}{225,228,232}
\definecolor{stageThreeGreen}{RGB}{0,0,255} 
\definecolor{stageFourGreen}{RGB}{0,0,255} 
\usepackage{tikz}
\usepackage{comment}
\usetikzlibrary{positioning,arrows.meta,fit,shapes.geometric}
\newcommand{\E}{\mathbb{E}}
\newcommand{\R}{\mathbb{R}}
\newcommand{\CVaR}{\operatorname{CVaR}}
\newtheorem{proposition}{Proposition}
\RequirePackage[normalem]{ulem} 

\usepackage{color}
\usepackage{ulem}
\usepackage{url}
\usepackage{comment}
\usepackage{lscape}
\usepackage{setspace}
\usepackage{boldline}

\newif\ifshowchanges
\showchangestrue 
\makeatletter
\renewcommand\floatc@ruled[2]{{\color{black}{\@fs@cfont #1} #2\par}}
\let\tcstoriginalalgorithmstyle\fst@algorithm
\renewcommand\fst@algorithm{%
  \tcstoriginalalgorithmstyle
  \def\@fs@pre{{\color{black}\hrule height.8pt depth0pt}\kern2pt}%
  \def\@fs@mid{\kern2pt{\color{black}\hrule}\kern2pt}%
  \def\@fs@post{\kern2pt{\color{black}\hrule}\relax}}
\makeatother
\ifshowchanges
  
  \newcommand{\Erase}[1]{}
\else
  
  \newcommand{\Erase}[1]{}
\fi

\begin{document}

\title{
Risk-Aware Off-Road Obstacle Avoidance\\ With Coherent Gaussian-Process Sampling
}

\author{Nobuaki~Aoki, Hojin~Lee, Stefan~Sosnowski, and~Sandra~Hirche%

\thanks{This work was supported by the European Union's Horizon Europe innovation action program under Grant Agreement No. 101093822 (SeaClear2.0) and funded by the Deutsche Forschungsgemeinschaft (DFG, German Research Foundation) -- Project number 535860958 (FOR 5785, ALeSCo).}%
\thanks{N. Aoki, S. Sosnowski, and S. Hirche are with the Chair of Information-oriented Control, Technical University of Munich, 80333 Munich, Germany.}%
\thanks{H. Lee and S. Hirche are with the Munich Institute of Robotics and Machine Intelligence (MIRMI), Technical University of Munich, 80797 Munich, Germany.}%
\thanks{Corresponding author: Nobuaki Aoki  (nobuaki.aoki@tum.de).}
}

\markboth{Preprint submitted to IEEE Transactions on Control Systems Technology}
{Aoki: Risk-Aware Off-Road Obstacle Avoidance With Coherent Gaussian-Process Sampling}

\IEEEaftertitletext{%
  \begin{center}
  \begin{minipage}{0.94\textwidth}
  \centering\footnotesize\itshape
  This work has been submitted to the IEEE for possible publication.
  Copyright may be transferred without notice, after which this version may no longer be accessible.
  \end{minipage}
  \end{center}\vspace{0.5\baselineskip}%
}

\maketitle

\begin{abstract}
Autonomous off-road vehicles must avoid obstacles while maintaining progress despite uncertain terrain-dependent dynamics. Motion prediction errors can accumulate over a maneuver, making accurate uncertainty propagation essential for evaluating collision risk. Gaussian processes (GPs) can learn residual dynamics online and quantify model uncertainty. However, sampling residual errors independently at successive prediction steps can misrepresent the effects of persistent model errors on future trajectories. We propose a risk-aware model predictive path integral (MPPI) controller that propagates this uncertainty through coherent GP posterior-function sampling: each sampled residual dynamics function is evaluated consistently along the prediction horizon. For each evaluated control sequence, we compute the maximum obstacle-clearance shortfall in each sampled rollout and aggregate these losses using the conditional value at risk (CVaR).  Selective risk evaluation limits computation, while feasibility checks guide action selection. In high-fidelity multibody vehicle simulations, the proposed controller achieves higher collision-free goal-reaching rates than three uncertainty-aware control baselines. Matched comparisons with stepwise-independent sampling show that preserving GP posterior dependence affects risk estimates, control selection, and navigation outcomes. The mean computation time is 68.6 ms on an NVIDIA RTX 2080 Ti, supporting 10-Hz control.

\end{abstract}

\begin{IEEEkeywords}
Gaussian processes, model predictive path integral control, off-road robotics, online learning, risk-aware control, uncertainty propagation.
\end{IEEEkeywords}

\section{Introduction}
\label{sec:introduction}

\IEEEPARstart{O}{ff-road} autonomous vehicles must reach their goals without colliding with obstacles, despite terrain-dependent variations in traction and wheel slip, which are difficult to model in advance.
Near obstacles, the resulting errors in the predicted vehicle motion can lead to collisions, whereas overly conservative control may prevent the vehicle from reaching its goal~\cite{knaup2023offroad,cai2023traversability,brunke2022safelearning}.
Effective off-road navigation therefore requires both accurate dynamics predictions and control decisions that account for the remaining model uncertainty.

\begin{figure}[!t]
\centering
\includegraphics[width=0.90 \hsize]{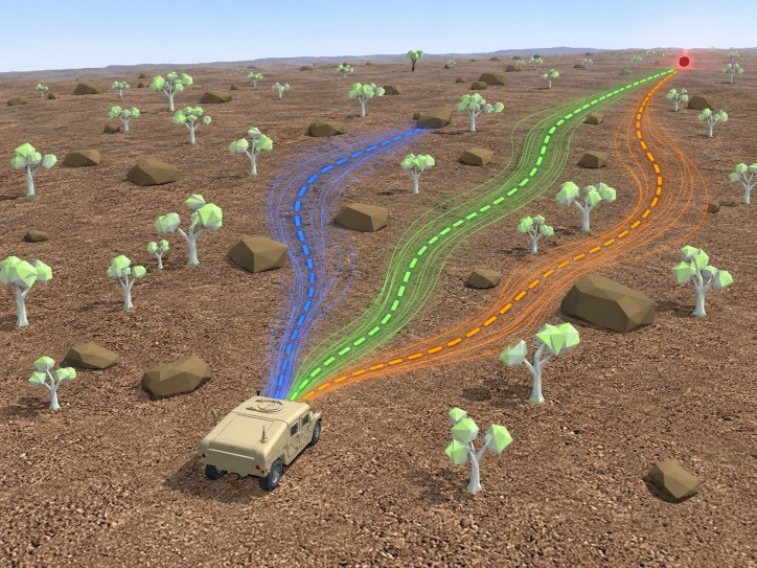}
\caption{Proposed risk-aware control approach: each candidate control sequence (colored line) is simulated under several sampled residual-dynamics functions.}
\label{fig:simulator_overview}
\end{figure}

Learning-based model predictive control (MPC) can improve prediction accuracy by learning residual dynamics from data, possibly online~\cite{hewing2020cautious,wang2023offroadgp}.
Probabilistic models such as Gaussian processes (GPs) and neural-network ensembles additionally quantify the remaining model uncertainty~\cite{scampicchio2025gpsurvey,chua2018pets}.
Uncertainty-aware controllers propagate model uncertainty along predicted trajectories and incorporate it into control decisions through tightened constraints or risk-sensitive costs~\cite{knaup2023offroad,trivedi2025gpcc,yin2023cvar,lew2024riskaverse}.
In GP-based dynamics prediction, successive model evaluations are often treated as independent for computational tractability.
However, uncertainty in the underlying residual dynamics can induce correlated prediction errors: for example, underestimated lateral slip may persist across successive prediction steps.
Such errors can accumulate along a maneuver instead of averaging out, and neglecting their dependence can distort trajectory-level collision risk estimates~\cite{hewing2020trajectory}.
Incorporating this dependence into trajectory-level risk evaluation and exploiting the resulting risk estimates for real-time control decisions remain challenging.

In this paper, we develop a risk-aware model predictive path integral (MPPI) controller~\cite{williams2017mppi,williams_mppi_2017icra} for off-road obstacle avoidance.
The residual dynamics are learned online with GPs, whose posterior is a distribution over functions and thus encodes dependencies between function evaluations.
Instead of independently sampling residual values at each prediction step, we evaluate each function sampled from the GP posterior consistently throughout a rollout, which we call coherent posterior-function sampling (Fig.~\ref{fig:simulator_overview}).
Trajectory risk is evaluated using the conditional value at risk (CVaR)~\cite{rockafellar2002conditional} of the maximum obstacle-clearance shortfall.
MPPI's parallelizable structure enables batched Monte Carlo rollouts across candidates and sampled functions on a GPU.
High-fidelity multibody simulations with suspension, powertrain, and wheel--terrain contact dynamics demonstrate higher collision-free goal-reaching rates than uncertainty-aware baselines and computational feasibility at 10~Hz.

\subsection{Related Work}
\label{sec:related_works}
Risk-aware predictive control under learned dynamics uncertainty involves uncertainty representation and propagation, trajectory-risk-aware control, and online model adaptation.

\subsubsection{Representation and propagation of model uncertainty}
Accurate trajectory-risk estimation requires appropriate representation and propagation of model uncertainty.
Neural-network ensembles~\cite{chua2018pets} and evidential models~\cite{cai2024evora} quantify uncertainty in learned dynamics and terrain traversability, respectively.
GPs offer data-efficient learning and explicit posterior covariances between predictions at different inputs, making them attractive for residual learning in MPC~\cite{hewing2020cautious,scampicchio2025gpsurvey,torrente2021quad,wang2023offroadgp,aoki2026toia}.
Moment-based uncertainty propagation approximates predicted state distributions through their means and covariances, using techniques such as linearization and the unscented transform~\cite{hewing2020cautious,trivedi2025gpcc,mohamed2025umppi}.
Moment-based approximations are computationally tractable, whereas sampling-based approaches can represent non-Gaussian trajectory distributions.
For GP dynamics, independently drawing residual values from posterior marginals at successive prediction steps neglects the correlations between function evaluations and can substantially distort trajectory uncertainty~\cite{hewing2020trajectory}.
A similar distinction arises in ensemble-based dynamics learning, where retaining the same ensemble member throughout a rollout accounts for persistent model uncertainty~\cite{chua2018pets}.
Function samples of a GP posterior can be generated efficiently by pathwise conditioning~\cite{wilson2020functions} and have been used to satisfy constraints with high probability in gradient-based GP-MPC~\cite{prajapat2024consistentgp}.
However, these studies do not address trajectory-level risk evaluation across many candidate control sequences in sampling-based MPC.

\subsubsection{Risk-aware predictive control}
Given a description of trajectory uncertainty, the controller must translate it into control decisions.
Stochastic MPC with chance constraints is a widely used approach, in which the state covariance is propagated or steered and the constraints are tightened accordingly, as demonstrated for off-road driving~\cite{knaup2023offroad} and, with GP residual models, for mobile-robot navigation~\cite{trivedi2025gpcc}.
These methods provide interpretable safety margins, but typically rely on Gaussian approximations and impose constraints at individual prediction steps, whereas collision risk concerns the entire trajectory.
Another approach embeds risk measures into sampling-based MPC: risk-aware MPPI variants penalize the CVaR of costs under sampled disturbances~\cite{yin2023cvar}, use the predictive mean and variance of a GP disturbance model~\cite{edma2025gpramppi}, or propagate state uncertainty with the unscented transform~\cite{mohamed2025umppi}.
Their forward-simulation-based structure accommodates nonlinear dynamics, nonconvex obstacle constraints, and tail-sensitive risk measures.
However, these approaches do not explicitly address the propagation of GP posterior dependence in trajectory-level risk evaluation.
Risk measures applied to the maximum constraint violation over the prediction horizon have been studied in trajectory optimization through sample-average approximations under temporally correlated uncertainty~\cite{lew2024riskaverse}.
Although Monte Carlo risk estimation requires additional rollouts under uncertain dynamics, MPPI allows these rollouts to be evaluated in parallel.

\subsubsection{Online model adaptation}
Online GP-based MPC updates the posterior between control decisions and can retain stability and constraint satisfaction~\cite{maiworm2021onlinegpmc}. Active and dual approaches additionally choose inputs to acquire informative data~\cite{benciolini2025activeexploration,baltussen2026dualmpc,aoki2026toia}, and safety-oriented approaches maintain contingency or backup plans during learning~\cite{geurts2025contingency,vahs2026prmppi}.
Online model adaptation therefore requires efficient risk evaluation under the evolving GP posterior.
Moreover, in MPPI, subsequent clearance checks and fallback selection may override changes in the weighted sequence induced by risk estimates.
Whether preserving GP posterior dependence improves closed-loop obstacle avoidance therefore cannot be inferred from prediction accuracy alone.

\subsection{Contributions}
\label{sec:contribution}
This paper presents a novel risk-aware control framework for off-road obstacle avoidance under uncertain terrain-dependent vehicle dynamics, integrating online GP residual learning, coherent uncertainty propagation, and trajectory-level risk evaluation into MPPI. In particular:

\noindent 1) We quantify trajectory-level obstacle risk by the CVaR of the maximum obstacle-clearance shortfall over the prediction horizon.
Residual dynamics functions sampled from an online-updated GP posterior are held fixed throughout the prediction horizon and shared across candidates undergoing risk evaluation, accounting for persistent model errors under common dynamics realizations.

\noindent 2) We exploit the parallelizable structure of MPPI to evaluate candidate sequences under multiple GP posterior-function samples and aggregate their risks on a GPU.
{Efficient function sampling using random Fourier features and pathwise conditioning, combined with candidate screening based on predicted obstacle clearance, limits computational demands.}

\noindent 3) We derive bounds relating propagation-induced differences in candidate risk estimates to changes in MPPI weights and weighted control sequences, showing that only candidate-relative risk differences affect MPPI weighting.
Matched comparisons with stepwise-independent sampling further demonstrate how these differences affect applied control inputs and closed-loop navigation performance.

\subsection{Organization and Notation}
\label{sec:organization_notation}
Section~\ref{sec:problem_formulation} formulates the problem, Section~\ref{sec:proposed_method} presents the proposed controller, Sections~\ref{sec:experiment_setup} and~\ref{sec:results_and_discussion} describe the experimental setup and the results, and Section~\ref{sec:conclusion} concludes the paper.

\textit{Notation:}
Scalars, vectors, and matrices are denoted by italic, bold lowercase, and bold uppercase letters, e.g., the horizon length $H$, the state $\mathbf{x}_k\in\mathbb{R}^6$, and the Gram matrix ${ \mathbf{K}_{\mathcal D_j}}$. Bold uppercase letters with a candidate index denote sequences over the horizon, e.g., $\mathbf{U}_i=(\mathbf{u}_{i,0},\ldots,\mathbf{u}_{i,H-1})$.
We write $[\mathbf{v}]_j$ for the $j$-th component of $\mathbf{v}$, $[a]_+=\max\{a,0\}$, $\mathcal{N}(\boldsymbol{\mu},\boldsymbol{\Sigma})$ for a Gaussian distribution with mean $\boldsymbol{\mu}$ and covariance $\boldsymbol{\Sigma}$, and $\mathbb{E}[\cdot]$ for the expectation.
The indices $k$, $h$, $i$, and $m$ refer to closed-loop time, prediction step, candidate control sequence, and posterior-function sample, respectively.

\section{Problem Formulation and Preliminaries}
\label{sec:problem_formulation}
{This section introduces the vehicle and GP residual models, formulates the control problem, and reviews MPPI.}

\subsection{Vehicle Dynamics}
\label{subsec:vehicle_dynamics}
\begin{figure}[!t]
\centering
\resizebox{0.91\columnwidth}{!}{
\begin{tikzpicture}[x=0.94cm,y=0.94cm,>={Stealth[length=1.6mm,width=1.2mm]},font=\footnotesize,line cap=round]
  \def\yaw{20}   
  \def\steer{22} 

  \draw[->,thin] (0,0) -- (0.9,0) node[below,inner sep=2pt] {$X$};
  \draw[->,thin] (0,0) -- (0,0.75) node[left,inner sep=2pt] {$Y$};

  \draw[dashed,thick,black!50] (0.15,1.60) .. controls (1.5,1.5) and (3.3,2.75) .. (4.9,3.0)
                               .. controls (6.0,3.15) and (6.8,2.75) .. (7.42,2.38);
  \node[black!65] at (5.75,3.28) {$\Gamma$};
  \draw[thick,black!50,fill=black!6] (7.75,2.20) circle (0.40);
  \node[black!80] at (7.75,2.20) {$\mathcal G$};

  \fill[black!38] (5.45,0.55) rectangle (6.75,1.72);
  \node[white] at (6.10,1.13) {$\mathcal O$};

  \begin{scope}[shift={(1.60,1.35)},rotate=\yaw]
    \draw[thick,rounded corners=1.2pt,fill=blue!4] (-0.60,-0.72) rectangle (2.90,0.72);
    \coordinate (FR) at (2.90,-0.72);
    \coordinate (RA) at (-0.1,0);
    \draw[black!55] (0,-0.72) -- (0,0.72);
    \draw[black!55] (2.30,-0.72) -- (2.30,0.72);
    \fill[black!80,rounded corners=0.6pt] (-0.32,0.62) rectangle (0.32,0.82);
    \fill[black!80,rounded corners=0.6pt] (-0.32,-0.82) rectangle (0.32,-0.62);
    \begin{scope}[shift={(2.30,0.72)},rotate=\steer]
      \fill[black!80,rounded corners=0.6pt] (-0.32,-0.10) rectangle (0.32,0.10);
      \draw[densely dotted] (0.32,0) -- (1.00,0);
    \end{scope}
    \begin{scope}[shift={(2.30,-0.72)},rotate=\steer]
      \fill[black!80,rounded corners=0.6pt] (-0.32,-0.10) rectangle (0.32,0.10);
    \end{scope}
    \draw[densely dotted] (2.30,0.72) -- (3.30,0.72);
    \draw[->,thin] (3.15,0.72) arc[start angle=0,end angle=\steer,radius=0.85];
    \node at (3.42,0.90) {$\delta$};
    \coordinate (CG) at (1.20,0);
    \draw[fill=white] (1.20,0) circle (0.075);
    \fill (1.20,0) -- (1.275,0) arc[start angle=0,end angle=90,radius=0.075] -- cycle;
    \fill (1.20,0) -- (1.125,0) arc[start angle=180,end angle=270,radius=0.075] -- cycle;
    \draw[->,thick,blue!70!black] (CG) -- (2.00,0);
    \node[blue!70!black] at (1.75,0.16) {$v_x$};
    \draw[->,thick,blue!70!black] (CG) -- (1.20,0.57);
    \node[blue!70!black] at (1.00,0.44) {$v_y$};
    \draw[->,thick,blue!70!black] (CG) ++(195:0.30) arc[start angle=195,end angle=335,radius=0.30];
    \node[blue!70!black] at (1.20,-0.46) {$r$};
    \node[above left,inner sep=2pt] at (RA) {$R$};
    \draw[|<->|,thin] (0,-1.00) -- (1.20,-1.00) node[midway,below,inner sep=1.5pt] {$l_r$};
    \draw[|<->|,thin] (0,-1.42) -- (2.30,-1.42) node[midway,below,inner sep=1.5pt] {$L$};
    \fill (0,0) circle (0.055);
  \end{scope}

  \draw[densely dotted] (CG) -- ++(1.35,0);
  \draw[->,thin] (CG) ++(1.15,0) arc[start angle=0,end angle=\yaw,radius=1.15];
  \path (CG) ++(\yaw/2:1.44) node {$\psi$};
  \node[anchor=east,inner sep=1pt] (XY) at (0.98,0.93) {$(X,Y)$};
  \draw[thin,black!60] (XY.east) -- (CG);

  \draw[<->,thick,red!75!black] (FR) -- (5.45,1.72);
  \path (FR) -- (5.45,1.72) node[midway,above,sloped,red!75!black,inner sep=2pt] {$c(\mathbf x)$};
\end{tikzpicture}}
\caption{Planar vehicle state at the CG, {steering angle $\delta$, rear-axle point $R$ and its reference path $\Gamma$, goal region $\mathcal G$, obstacle $\mathcal O$, and clearance $c(\mathbf x)$} (schematic).}
\label{fig:vehicle_model}
\end{figure}
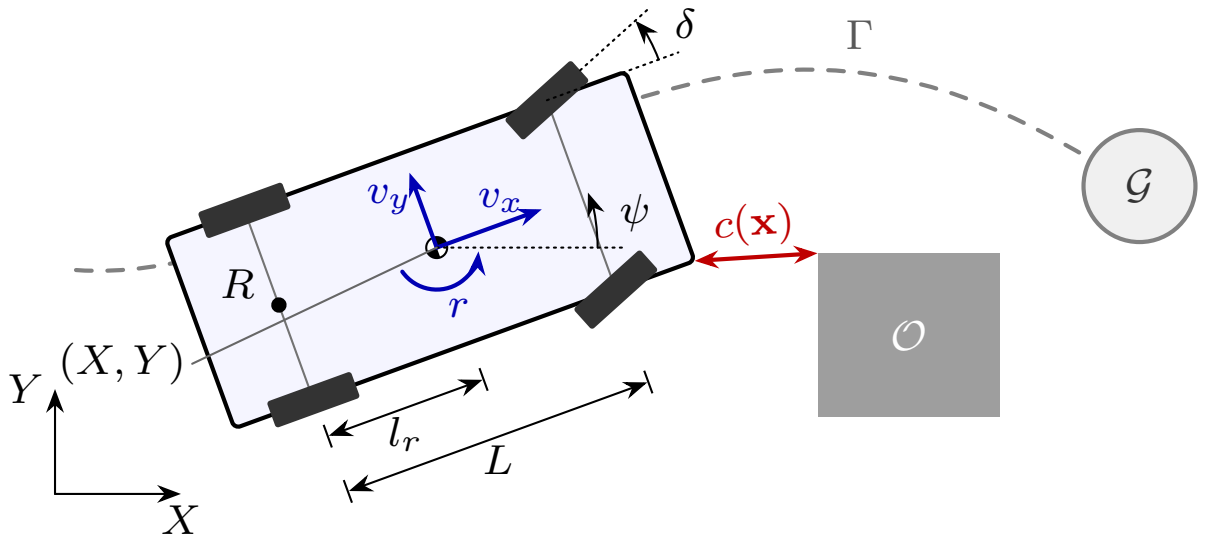

We consider an off-road vehicle whose velocity dynamics over a control interval $\Delta t_c>0$ are modeled as
\begin{equation}
\mathbf v_{k+1}=\mathbf f_{\rm nom,v}(\mathbf x_k,\mathbf u_k)+\mathbf f(\mathbf z_k),
\label{eq:system}
\end{equation}

where $\mathbf f_{\rm nom,v}{ (\cdot,\cdot)}$ is the known nominal velocity transition, $\mathbf f{ (\cdot)}$ is the unknown residual dynamics, and \(\mathbf z_k\) is the residual-model input feature vector defined in \eqref{eq:residual_features}.
At discrete time $k\in\mathbb N_0$, the state and input are
\begin{align}
\mathbf x_k&=[X_k,Y_k,\psi_k,v_{x,k},v_{y,k},r_k]^\top\in\mathcal X\subseteq\R^6,\\
\mathbf u_k&=[u_{p,k},u_{s,k}]^\top\in\mathcal U=[-1,1]^2.
\end{align}
As illustrated in Fig.~\ref{fig:vehicle_model}, $(X_k,Y_k)$ denotes the planar position of the chassis center of gravity (CG) in the world frame, and $\psi_k$ is the yaw angle.
The velocity-state vector $\mathbf v_k=[v_{x,k},v_{y,k},r_k]^\top\in\R^3$ contains the longitudinal and lateral velocities of the CG in the body frame and the angular velocity about the body-frame vertical axis.
The inputs $u_{p,k}$ and $u_{s,k}$ are normalized throttle/braking (without reverse gear) and steering commands, with steering angle $\delta_k=\delta_{\max}u_{s,k}$, where $\delta_{\max}$ is the maximum steering angle.

The nominal velocity transition $\mathbf f_{\rm nom,v}:\mathcal X\times\mathcal U\to\R^3$ is obtained by integrating the following reduced-order model over $\Delta t_c$ with constant control inputs:
\begin{alignat}{2}
&\dot X=v_x\cos\psi-v_y\sin\psi,
&\; &\dot v_x=g_+([u_p]_+)-b_{\rm eff}+rv_y+g_{bx}
\notag\\
&\dot Y=v_x\sin\psi+v_y\cos\psi,
&\; &\dot v_y=(l_r r-v_y)/\tau_v+g_{by}
\notag\\
&\dot\psi=r,
&\; &\dot r=\bigl(\tfrac{v_x}{L}\tan(\delta_{\max}u_s)-r\bigr)/\tau_r.
\raisetag{2.5ex}
\label{eq:kinematics}
\end{alignat}
{The equations for $(X,Y,\psi)$ describe planar kinematics, and those for $(v_x,v_y,r)$ model the velocity dynamics.}
Here, $g_+$ and $b_{\rm eff}$ denote throttle acceleration and braking deceleration, respectively, and $g_{bx}$ and $g_{by}$ are body-frame gravity projections determined from the local terrain geometry.
{The lateral velocity and yaw rate are driven toward the kinematic single-track responses $l_r r$ and $(v_x/L)\tan\delta$ by first-order terms with time constants $\tau_v$ and $\tau_r$, respectively. Here, $L$ is the effective wheelbase and $l_r$ the distance from the CG to the rear axle. The kinematic responses follow from ideal rolling without lateral slip at the wheels.}
The integration scheme and model parameters are given in Appendix~\ref{app:repro}.

Although the nominal model accounts for the longitudinal input response, lateral and yaw relaxation, and terrain inclination, it does not explicitly model tire--terrain interaction, load transfer, suspension, or powertrain dynamics.
Their effects on the velocity transition are approximated by the {feature-based} residual function
$\mathbf f:\mathcal Z\to\R^3$, evaluated at
\begin{equation}
\begin{aligned}
\mathbf z_k
&=[v_{x,k},v_{y,k},r_k,u_{p,k},u_{s,k},\chi_k]^\top
\in\mathcal Z\subseteq\R^6,\\
\chi_k&=v_{x,k}-v_{x,k-1}.
\end{aligned}
\label{eq:residual_features}
\end{equation}
The residual depends on the vehicle velocities, control inputs, and recent longitudinal motion, rather than directly on the absolute position and heading.
{Since internal states such as those of the suspension and powertrain are not included in $\mathbf z_k$, this feature-based representation is itself an approximation.}

We assume that the vehicle state is available at every control step and that the terrain geometry is known.
The terrain-dependent velocity response, however, is uncertain and must be learned from measurements.

\subsection{Gaussian Process Model of the Residual Dynamics}
\label{subsec:gp_model}

Given a measured state transition, the residual observation is
\begin{equation}
\Delta\mathbf v_k
=
\mathbf v_{k+1}^{\rm meas}
-
\mathbf f_{\rm nom,v}(\mathbf x_k,\mathbf u_k).
\label{eq:generic_endpoint_residual}
\end{equation}

The three components $f_j$, $j\in\{1,2,3\}$, of the residual model $\mathbf f$ are represented by independent scalar GPs with zero-mean priors and squared-exponential (radial basis function, RBF) kernels.
The zero prior mean retains the nominal prediction in the absence of observations, while the independent models neglect cross-component correlations to reduce computational demands.

{Let $\mathcal D_{j,k}$ denote the dataset for component $j$ at control step $k$, and let $\mathcal D_k=(\mathcal D_{1,k},\mathcal D_{2,k},\mathcal D_{3,k})$. For a fixed planning step, we omit the time index and write $\mathcal D_j=\{(\mathbf z_n,[\Delta\mathbf v_n]_j)\}_{n=1}^{N_j}$ for the current feature--residual pairs and $\mathcal D=(\mathcal D_1,\mathcal D_2,\mathcal D_3)$.}
The inputs are standardized and targets scaled without centering.
{Let $y_n$ denote the normalized residual target and $\mathbf y=(y_1,\ldots,y_{N_j})^\top$ collect these targets.}
{In the GP equations below, $\mathbf z$, $\mathbf z_n$, and the scalar function $f_j$ are expressed in normalized coordinates. Other component indices are suppressed for notational simplicity.}
The observation model is
\begin{equation}
y_n={ f_j}(\mathbf z_n)+\varepsilon_n,\qquad
\varepsilon_n\sim\mathcal N(0,{\sigma_\varepsilon^2}),
\end{equation}
where the observation noise is assumed independent across training samples.
Let \(k(\cdot,\cdot)\) denote the prior covariance kernel
of the scalar GP.
The posterior mean and covariance in normalized coordinates are
\begin{align}
\mu(\mathbf z\mid{ \mathcal D_j})
&=\mathbf k_z^\top\mathbf Q^{-1}\mathbf y,\\
k(\mathbf z,\mathbf z'\mid{ \mathcal D_j})
&=k(\mathbf z,\mathbf z')
-\mathbf k_z^\top\mathbf Q^{-1}\mathbf k_{z'},
\label{eq:gp_cov}
\end{align}
where $\mathbf Q={ \mathbf K_{\mathcal D_j}}+{\sigma_\varepsilon^2}\mathbf I$,
$[{ \mathbf K_{\mathcal D_j}}]_{n,n'}=k(\mathbf z_n,\mathbf z_{n'})$,
$[\mathbf k_z]_n=k(\mathbf z_n,\mathbf z)$, and ${\sigma_\varepsilon^2}$ is the observation-noise variance in normalized target units.
The posterior covariance~\eqref{eq:gp_cov} is generally nonzero for distinct inputs, capturing dependencies not represented by marginal variances alone.

New residual observations update the GPs online, while the kernel hyperparameters remain fixed.
These updates are passive, without an explicit information acquisition objective.

Since vehicle responses can differ substantially across terrain types, separate residual models can be maintained for different terrain classes.
The following formulation is presented for a single residual model for notational simplicity.

\subsection{Risk-Aware Navigation Problem}
\label{subsec:navigation_problem}

The control objective is to reach a goal region $\mathcal G\subseteq\R^2$ along a reference path $\Gamma$ while avoiding obstacles $\mathcal O\subseteq\R^2$.
We assume that the goal, reference path, and obstacle geometry are known, focusing on dynamics uncertainty rather than perception or mapping uncertainty.

At time step $k$, consider a control sequence $\mathbf U=(\mathbf u_0,\ldots,\mathbf u_{H-1})\in\mathcal U^H$ over a prediction horizon of $H$ steps.

For a residual model $\mathbf f$, the predicted trajectory
$\mathbf X(\mathbf U;\mathbf f)=(\mathbf x_0,\ldots,\mathbf x_H)$ is initialized at $\mathbf x_0=\mathbf x_k$ and propagated using~\eqref{eq:system} and the planar kinematics in~\eqref{eq:kinematics}, with pose integrated from the residual-corrected body velocities. The feature $\chi$ uses measured velocity history initially and predicted velocity increments thereafter.

Let $c(\mathbf x)$ denote the signed clearance between the conservative vehicle envelope and the obstacles, with positive values indicating separation and negative values indicating penetration.
Unlike a binary collision indicator, signed clearance quantifies obstacle proximity and penetration.
The predicted clearance at step $h$ is $c_h(\mathbf U;\mathbf f)=c(\mathbf x_h(\mathbf U;\mathbf f))$, where $\mathbf x_h(\mathbf U;\mathbf f)$ is the $h$-th state of $\mathbf X(\mathbf U;\mathbf f)$.

Let $\bm\mu(\cdot)$ denote the vector-valued posterior-mean residual function obtained by transforming the three scalar GP posterior means back to physical units.
The desired risk-aware finite-horizon control problem is
\begin{equation}
\begin{aligned}
\min_{\mathbf U\in\mathcal U^H}\quad
&J_{\rm nav}(\mathbf U)
+\eta\mathcal R_{\mathcal D}(\mathbf U)\\
\mathrm{s.t.}\quad
&c_h(\mathbf U;\bm\mu)\geq0,
\quad h=1,\ldots,H,
\end{aligned}
\label{eq:risk_aware_ocp}
\end{equation}
where $J_{\rm nav}:\mathcal U^H\to\mathbb R$ is the navigation cost evaluated along the deterministic posterior-mean trajectory $\mathbf X(\mathbf U;\bm\mu)$.
It penalizes reference-tracking errors, speed-limit violations, and control effort, while rewarding progress toward the goal.
The risk functional $\mathcal R_{\mathcal D}:\mathcal U^H\to\mathbb R_{\geq 0}$ quantifies the severity of potential obstacle proximity or collision across trajectories $\mathbf X(\mathbf U;\mathbf f)$ induced by residual functions $\mathbf f$ distributed according to the current GP posterior.
The weight $\eta\geq 0$ trades off navigation performance and trajectory risk.

The risk enters as a soft cost, while the clearance constraint requires collision avoidance under the posterior-mean dynamics.
The proposed solution does not require the navigation cost or clearance function to be continuous, differentiable, or convex.
The controller must determine a control input within each control interval $\Delta t_c$, accounting for trajectory risk under the evolving GP posterior.

\subsection{Model Predictive Path Integral Control}
\label{subsec:receding_horizon}

MPPI~\cite{williams_mppi_2017icra,williams2017mppi} is a sampling-based MPC method that relies on forward rollouts of the prediction model and cost evaluations, making it suitable for problems such as~\eqref{eq:risk_aware_ocp}.
At time step $k$, let $\bar{\mathbf U}=(\bar{\mathbf u}_0,\ldots,\bar{\mathbf u}_{H-1})$ be the warm-start control sequence for candidate sampling, typically obtained by shifting the sequence selected at the previous control step.
MPPI generates $K$ candidate control sequences $\mathbf U_i=(\mathbf u_{i,0},\ldots,\mathbf u_{i,H-1})$, $i\in\{1,\ldots,K\}$, with
\begin{equation}
\mathbf u_{i,h}=\operatorname{clip}_{\mathcal U}(\bar{\mathbf u}_h+\bm\epsilon_{i,h}),\quad
\bm\epsilon_{i,h}\sim\mathcal N(\mathbf 0,\bm\Sigma_u),
\label{eq:mppi_candidate_sampling}
\end{equation}
for $h=0,\ldots,H-1$, where $\operatorname{clip}_{\mathcal U}$ saturates the inputs to $\mathcal U$ and $\bm\Sigma_u$ is the marginal perturbation covariance.

Each sampled control sequence is rolled out to obtain $\mathbf x_{i,h}=\mathbf x_h(\mathbf U_i;\mathbf f)$ and assigned a cost $J_i$, which may consist of stage costs $\ell(\mathbf x_{i,h+1},\mathbf u_{i,h})$ summed over the horizon and a terminal cost $\ell_T(\mathbf x_{i,H})$.
With $J_{\min}=\min_i J_i$ and the temperature $\lambda>0$, the weights
\begin{equation}
w_i=\frac{\exp[-(J_i-J_{\min})/\lambda]}{\sum_{i'=1}^{K}\exp[-(J_{i'}-J_{\min})/\lambda]}
\label{eq:mppi-weights}
\end{equation}
define the updated control sequence $\sum_{i=1}^{K}w_i\mathbf U_i$. In receding-horizon control, the first input of the selected sequence is applied before replanning at the next time step.
A small $\lambda$ concentrates the weights on the candidates with the lowest costs.
The trajectory rollouts for different candidate control
sequences can be computed in parallel.
Section~\ref{sec:proposed_method} exploits this structure to incorporate trajectory-level risk into MPPI.

\section{Risk-Aware MPPI with Posterior-Function Sampling}
\label{sec:proposed_method}

\begin{figure*}[!t]
\centering
\includegraphics[width=0.92\textwidth]{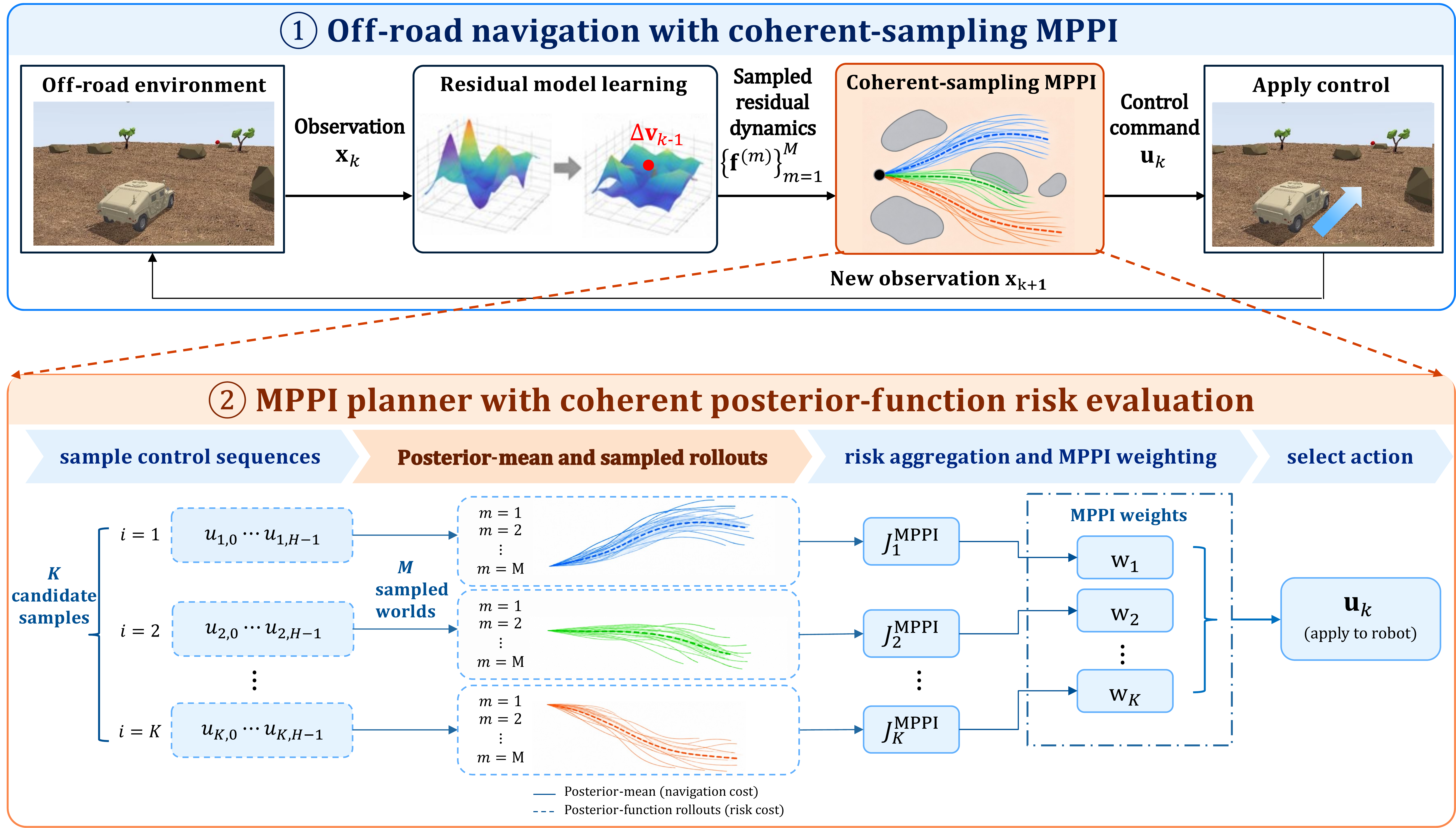}
\caption{Overview of risk-aware MPPI with coherent GP posterior-function sampling. Navigation costs and initial clearance screening are evaluated on posterior-mean trajectories. When posterior risk is activated, trajectory-level clearance shortfall is evaluated across persistent posterior-function samples and aggregated by expectation or CVaR before MPPI weighting and final action selection. }
\label{fig:schematic}
\end{figure*}

To address~\eqref{eq:risk_aware_ocp}  within the control interval, we adopt a clearance-prioritized approximation that combines MPPI with trajectory-level obstacle risk evaluated under coherent GP posterior-function samples.
Candidate navigation costs and initial clearance screening are evaluated using GP posterior-mean dynamics, while sampled posterior functions are used to estimate trajectory risk for admitted candidates when the risk-activation condition is satisfied.
The resulting risk-aware MPPI weights are combined with clearance-prioritized action selection and a final predicted-collision check.
Fig.~\ref{fig:schematic} illustrates the controller and online learning framework, while Algorithm~\ref{alg:coherent-risk-aware-MPPI} summarizes the planning and action-selection procedure.

\begin{algorithm}[!t]
\caption{Coherent Posterior-Function Risk-Aware MPPI}
\label{alg:coherent-risk-aware-MPPI}
\begin{algorithmic}[1]
\STATE \label{algline:candidates} Shift the previous input sequence and generate $K$ bounded candidate sequences.
\STATE \label{algline:mean-rollout} Roll out candidates and warm start with posterior-mean dynamics. Compute $J_{\rm nav}$ up to $h^\star$ and clearance shortfall over $H$.
\STATE \label{algline:eligibility} Form $\mathcal A_\mu$ and $\mathcal S_\mu$ from mean-model shortfalls $g_i$.
\IF{$\eta>0$ \AND $\mathcal S_\mu\neq\emptyset$} \label{algline:risk-gate}
  \STATE \label{algline:world-samples} Sample $M$ worlds $\{\mathbf f^{(m)}\}_{m=1}^M$ from the current GP posterior.
  \STATE \label{algline:world-persistence} Keep each sampled function fixed over $H$ steps.
  \STATE \label{algline:risk-rollouts} Roll out each $i\in\mathcal A_\mu$ in the same $M$ worlds.
  \STATE \label{algline:risk-weight} Compute $\widehat R_{\alpha,M}(\mathbf U_i)$ and weight using $J_{\rm nav}+\eta\widehat R_{\alpha,M}$.
\ELSE
  \STATE \label{algline:nav-weight} Compute weights from $J_{\rm nav}$ on $\mathcal A_\mu$.
\ENDIF
\STATE \label{algline:weighted-sequence} Aggregate and clamp the weighted sequence and re-roll it with posterior-mean dynamics.
\STATE \label{algline:margin-check} Test the weighted sequence against the preferred margin.
\IF{the weighted sequence violates the preferred margin} \label{algline:fallback-gate}
  \STATE \label{algline:fallback} Consider alternative sequences ranked by mean-model shortfall and navigation cost without recomputing risk.
\ENDIF
\STATE \label{algline:final-collision} Check the selected continuation for predicted geometric collision over $H$ steps.
\IF{no collision-free continuation is found} \label{algline:collision-gate}
  \STATE \label{algline:ncc} Record No Collision-Free Candidate (NCC) and terminate.
\ELSE
  \STATE \label{algline:execute} Execute the first action and retain the selected sequence as warm start.
\ENDIF
\end{algorithmic}
\end{algorithm}

\subsection{Coherent uncertainty propagation and trajectory risk}
\label{subsec:Method-Coherent_uncertainty_propagation}
Stepwise-independent GP propagation draws a new residual value from the GP one-point posterior at each prediction step, neglecting dependencies between successive function evaluations~\cite{hewing2020trajectory}.

Persistent errors in predicted vehicle dynamics can accumulate over the prediction horizon, leading to substantial position and heading errors.
As an illustrative example, consider the accumulation of lateral-velocity prediction errors into lateral-position error over $H$ equal-length steps,
$e_H=\Delta t_c\sum_{h=1}^H e_{v,h}$,
where each lateral-velocity prediction error $e_{v,h}$ has variance $\sigma^2$ and each distinct pair has correlation $\rho_e$.
Then
\begin{equation}
\operatorname{Var}(e_H)=(\Delta t_c)^2\sigma^2
\big[H+\rho_e H(H-1)\big].
\label{eq:driftaccumulation}
\end{equation}
Uncorrelated  errors ($\rho_e=0$) yield variance proportional to $H$, whereas perfectly correlated errors ($\rho_e=1$) yield variance proportional to $H^2$.
Thus, neglecting positive temporal correlations can substantially underestimate cross-track uncertainty near obstacles.
This illustrates why accounting for persistent residual errors is particularly important over extended obstacle-avoidance maneuvers.

To preserve these dependencies, we instead sample residual functions from the GP posterior and evaluate each sampled function consistently throughout the prediction horizon.
The target posterior distribution for each sampled residual model is
$\mathbf f^{(m)}\sim p(\mathbf f\mid\mathcal D)$, $m=1,\ldots,M$.
Each vector-valued realization
$\mathbf f^{(m)}=(f_1^{(m)},f_2^{(m)},f_3^{(m)})^\top$,
comprising one function sample from each scalar residual GP, is referred to as a world.
Within a world, the same sampled functions are evaluated at successive prediction steps, preserving posterior dependence between function evaluations.

When risk evaluation is activated, the same $M$ worlds are used for all admitted candidate sequences, with each world evaluated consistently throughout the prediction horizon  (lines~\ref{algline:world-samples}--\ref{algline:risk-rollouts} of Algorithm~\ref{alg:coherent-risk-aware-MPPI}).
This preserves posterior dependence between successive function evaluations and allows candidates to be compared under common dynamics realizations.

After executing the selected input and observing a new state transition, the residual dataset $\mathcal D_k$ is updated to $\mathcal D_{k+1}$.
New worlds are drawn from the updated GP posterior at the next control step if risk evaluation is activated.
Candidate admission and risk activation are specified in Section~\ref{subsec:risk_action_selection}, function sampling in Section~\ref{subsec:function_sampling_impl}, and dataset management in Section~\ref{subsec:experiment_vehicle_model}.

We introduce a preferred clearance margin $d_{\rm safe}\geq0$, where $d_{\rm safe}=0$ corresponds to the geometric collision boundary and positive values allow for additional clearance.
To specify the trajectory-level risk functional in~\eqref{eq:risk_aware_ocp}, following~\cite{lew2024riskaverse}, we define the loss of a candidate sequence $\mathbf U$ under a residual model $\mathbf f$ as the largest shortfall of the preferred obstacle-clearance margin over the prediction horizon,
\begin{equation}
G(\mathbf U;\mathbf f)=\max_{1\leq h\leq H}[d_{\rm safe}-c_h(\mathbf U;\mathbf f)]_+.
\label{eq:trajectory_clearance_loss}
\end{equation}

For an upper-tail risk preference $\alpha\in[0,1)$, we choose $\mathcal R_{\mathcal D}(\mathbf U)=R_{\alpha,\mathcal D}(\mathbf U)$, defined by the conditional value at risk (CVaR)~\cite{rockafellar2002conditional},
\begin{equation}
R_{\alpha,\mathcal D}(\mathbf U)=\CVaR_\alpha\bigl(G(\mathbf U;\mathbf f)\mid\mathcal D\bigr).
\label{eq:generic_cvar}
\end{equation}
CVaR averages the upper $(1-\alpha)$ tail of the loss distribution. {For $\alpha=0$, it reduces to the expected maximum clearance shortfall, referred to as EXP in the experiments.}
Given the $M$ sampled worlds $\mathbf f^{(1)},\ldots,\mathbf f^{(M)}$, the finite-world estimator is
\begin{equation}
\widehat R_{\alpha,M}(\mathbf U)=\min_{\tau\in\mathbb R}\left\{\tau+\frac{1}{(1-\alpha)M}\sum_{m=1}^M[G(\mathbf U;\mathbf f^{(m)})-\tau]_+\right\}.
\label{eq:empirical_cvar}
\end{equation}

\subsection{Risk-aware MPPI and action selection}
\label{subsec:risk_action_selection}
At each planning step $k$, the previously selected (committed) sequence is shifted to form the warm start $\bar{\mathbf U}$, and $K$ bounded candidates are generated according to~\eqref{eq:mppi_candidate_sampling}, with AR (1) temporal correlation specified in Table~\ref{tab:core_parameters}(b).
The candidates and warm start are rolled out under posterior-mean dynamics from $\mathbf x_k$ (lines~\ref{algline:candidates}--\ref{algline:mean-rollout} of Algorithm~\ref{alg:coherent-risk-aware-MPPI}).
The warm start is evaluated separately to determine the navigation-progress mode, but is not included in candidate screening, MPPI weighting, or fallback selection.
For each candidate, let $h^\star$ denote its first predicted goal-entry step, or $H$ if the goal is not reached within the prediction horizon.
The navigation cost $J_{\rm nav}$ is evaluated up to $h^\star$, whereas trajectory risk and the final predicted-collision check are evaluated over all $H$ steps.
The reference-guided navigation cost is specified in Section~\ref{subsec:nav_cost_impl}.

\subsubsection{Collision clearance and candidate eligibility}
To prioritize obstacle clearance over navigation progress and limit the computational cost of risk evaluation, we screen candidate control sequences using the posterior-mean trajectories already computed for the navigation objective (line~\ref{algline:eligibility} of
Algorithm~\ref{alg:coherent-risk-aware-MPPI}).

Using the preferred clearance margin defined in Section~\ref{subsec:Method-Coherent_uncertainty_propagation}, the clearance-prioritized selection rule discourages maneuvers that approach obstacles too closely or are predicted to intersect them, even when they offer greater navigation progress.

For candidate $i$, the maximum preferred-margin shortfall under the posterior-mean dynamics is
\begin{equation}
g_i=G(\mathbf U_i;\bm\mu),
\qquad g_{\min}=\min_i g_i.
\end{equation}
For a numerical comparison tolerance $\varepsilon\ge0$, we define the set of candidates with near-minimum
shortfall, $\mathcal A_\mu$, and the set of candidates
satisfying the preferred clearance margin within tolerance,
$\mathcal S_\mu$, as
\begin{equation}
\mathcal A_\mu=\{i:g_i\le g_{\min}+\varepsilon\},
\qquad
\mathcal S_\mu=\{i:g_i\le\varepsilon\}.
\label{eq:mean_model_candidate_sets}
\end{equation}

In addressing~\eqref{eq:risk_aware_ocp}, this screening prioritizes minimizing the predicted clearance-margin shortfall over minimizing the risk-augmented navigation cost.
Only candidates in $\mathcal A_\mu$ are weighted.
Posterior risk is evaluated only when $\mathcal S_\mu\neq\emptyset$ and $\eta>0$.
When $\mathcal S_\mu=\emptyset$, we prioritize recovery
of predicted clearance by weighting the near-minimum-shortfall
candidates using navigation costs alone, without additional
posterior-world rollouts.
Since both candidate sets and navigation costs depend on
posterior-mean predictions, they are identical across
propagation schemes in a fixed planning context.

\subsubsection{Risk-aware MPPI weighting}
When $\eta>0$ and $\mathcal S_\mu\ne\emptyset$, the cost of each candidate $i\in\mathcal A_\mu$ is
\begin{equation}
J_i^{\rm MPPI}
=J_{\rm nav}(\mathbf U_i)
+\eta\widehat R_{\alpha,M}(\mathbf U_i).
\end{equation}
Otherwise, $J_i^{\rm MPPI}=J_{\rm nav}(\mathbf U_i)$, bypassing posterior risk.
With MPPI temperature $\lambda>0$, the weights for $i\in\mathcal A_\mu$ are
\begin{equation}
w_i=
\frac{\exp(-J_i^{\rm MPPI}/\lambda)}
{\sum_{i'\in\mathcal A_\mu}\exp(-J_{i'}^{\rm MPPI}/\lambda)},
\label{eq:general_mppi_weights}
\end{equation}
with $w_i=0$ for $i\notin\mathcal A_\mu$.

This conditional weighting, including the posterior sampling step, is summarized in lines~\ref{algline:risk-gate}--\ref{algline:nav-weight} of Algorithm~\ref{alg:coherent-risk-aware-MPPI}.

\subsubsection{Action selection and collision checking}
The controller aggregates the admitted control sequence inputs using their MPPI weights, clips the result to the action bounds, and rolls it out under posterior-mean dynamics (lines~\ref{algline:weighted-sequence}--\ref{algline:margin-check} of Algorithm~\ref{alg:coherent-risk-aware-MPPI}).
If this weighted sequence violates the preferred clearance margin, alternative sequences are considered according to their predicted mean-model shortfall and navigation cost (lines~\ref{algline:fallback-gate}--\ref{algline:fallback} of Algorithm~\ref{alg:coherent-risk-aware-MPPI}).
This alternative-selection procedure does not recompute posterior risk and can therefore override a risk-dependent change in the weighted sequence.
Before execution, a final mean-model collision check rejects any selected sequence with negative predicted signed clearance (lines~\ref{algline:final-collision}--\ref{algline:execute} of Algorithm~\ref{alg:coherent-risk-aware-MPPI}).
If no collision-free continuation is found, the controller records No Collision-Free Candidate (NCC) and terminates. Otherwise, it executes the first action of the selected sequence.

\subsection{Dependence and decision sensitivity}

The propagation schemes can alter candidate-specific trajectory risk without inducing a uniform risk ordering.
The following analysis shows how relative risk differences affect MPPI weights on fixed candidate support.
The applied action additionally depends on the clearance checks and fallback selection.

We compare coherent and independent uncertainty propagation ($s\in\{C,I\}$) at the same state and GP posterior, using the same nonempty candidate support $\mathcal E$ ($\mathcal A_\mu$ when risk is active), candidate sequences $\mathbf U_i$, navigation costs $J_i$, risk weight $\eta\ge0$, and temperature $\lambda>0$.
For fixed $\alpha\in[0,1)$, let $\hat r_i^s$ be the finite-world risk estimate $\widehat R_{\alpha,M}(\mathbf U_i)$ under scheme $s$, and set $\Delta_i^R=\hat r_i^C-\hat r_i^I$.
Denote by $w_i^s$ the softmax weights of $J_i+\eta\hat r_i^s$ on $\mathcal E$. For $i,i'\in\mathcal E$, the weight ratio satisfies
\begin{equation}
\log\frac{w_i^C/w_{i'}^C}{w_i^I/w_{i'}^I}
=-\frac{\eta}{\lambda}(\Delta_i^R-\Delta_{i'}^R).
\label{eq:weightidentity}
\end{equation}
Let $\Omega_R=\max_{i\in\mathcal E}\Delta_i^R-\min_{i\in\mathcal E}\Delta_i^R$ and $D_U=\max_{i,i'\in\mathcal E}\|\mathbf U_i-\mathbf U_{i'}\|$ for any norm on the control-sequence space. Define $\operatorname{TV}(\mathbf w^C,\mathbf w^I)=\tfrac12\|\mathbf w^C-\mathbf w^I\|_1$ and ${\tilde{\mathbf U}^{s}}=\sum_{i\in\mathcal E}w_i^s\mathbf U_i$.

\begin{proposition}[MPPI sensitivity to relative risk]
\label{prop:weight}
For two risk estimates on the same nonempty candidate support with fixed candidate sequences, navigation costs, $\eta\ge0$, and $\lambda>0$, the MPPI weight distributions satisfy
\begin{equation}
\operatorname{TV}(\mathbf w^C,\mathbf w^I)\le\min\left\{1,\frac{\eta\Omega_R}{4\lambda}\right\}.
\label{eq:tvbound}
\end{equation}
\end{proposition}
As a consequence, the MPPI-averaged sequences satisfy
\begin{equation}
\left\|{\tilde{\mathbf U}^{C}}-{\tilde{\mathbf U}^{I}}\right\|\le D_U\operatorname{TV}(\mathbf w^C,\mathbf w^I).
\label{eq:weightbound}
\end{equation}
The proofs are given in Appendix~\ref{app:weight_proof}.

A risk offset shared by all candidates leaves the weights unchanged. Proposition~\ref{prop:weight} bounds their sensitivity by the range of candidate-relative risk differences, scaled by the ratio of risk weight to temperature. Writing $q_{ii'}=J_i-J_{i'}+\eta(\hat r_i^I-\hat r_{i'}^I)$, a strict score-order reversal between two candidates occurs when $q_{ii'}[q_{ii'}+\eta(\Delta_i^R-\Delta_{i'}^R)]<0$. These relations concern MPPI weighting before the final clearance and collision checks.

Feasibility checks can cause discontinuous changes in the selected sequence (Appendix~\ref{app:switching}).
We therefore use same-state replay to trace changes in candidate risk and MPPI weights to committed actions, matching the state, GP posterior, candidate population, navigation costs, and final selection logic across propagation schemes.

\subsection{Computational implementation}
\label{subsec:computational_implementation}
\subsubsection{Efficient posterior-function sampling}
\label{subsec:function_sampling_impl}

The risk formulation does not require a particular representation of GP posterior-function samples.
In exact sequential sampling, each new function value is sampled conditionally on previously sampled values in the same world, at query locations determined by preceding predictions.
The conditioning set thus grows with the number of predictions, including those across candidates sharing a world.
To evaluate the same sampled function repeatedly without expanding this set, we use a finite-dimensional prior representation based on random Fourier features (RFFs), combined with pathwise conditioning.
RFFs approximate a stationary kernel using a finite-dimensional map of sinusoidal basis functions~\cite{rff2007neurips}.

Random frequencies are drawn from the Fourier spectrum of the kernel, yielding
\begin{equation}
k(\mathbf z,\mathbf z')
\approx
\boldsymbol\phi_{\mathrm{RFF}}(\mathbf z)^\top
\boldsymbol\phi_{\mathrm{RFF}}(\mathbf z'),
\end{equation}
where $\boldsymbol\phi_{\mathrm{RFF}}:\R^6\rightarrow\R^F$ is the random feature map with $F$ Fourier features, consistent with Table~\ref{tab:core_parameters}(b).

Using this finite-dimensional representation, we generate $M$ approximate prior-function samples for each scalar GP to construct the $M$ posterior worlds introduced in Section~\ref{subsec:Method-Coherent_uncertainty_propagation}.
Specifically, the $m$-th prior function, $m=1,\ldots,M$, is drawn as
\begin{equation}
\tilde f^{(m)}(\mathbf z)
=
\boldsymbol\phi_{\mathrm{RFF}}(\mathbf z)^\top
\mathbf w^{(m)},
\qquad
\mathbf w^{(m)}\sim\mathcal N(\mathbf 0,\mathbf I).
\end{equation}
Here, $\mathbf w^{(m)}$ is the Gaussian coefficient vector of the $m$-th prior function. The Fourier basis is shared across all $M$ samples of each scalar GP, with only the coefficient vector varying.

For component $j$, let $\mathbf Z_{\mathcal D_j}$ collect its normalized training inputs (the sample notation suppresses $j$).
Each prior function sample is then conditioned on the training data using Matheron's rule~\cite{wilson2020functions}.
For GP conditioning, we use the regularized covariance matrix $\mathbf K_{\mathcal D_j}+\bm\Sigma_{\rm fit}$,
where $\bm\Sigma_{\rm fit}=\bm\Sigma_{\rm obs}+\epsilon_{\rm jit}\mathbf I$, $\bm\Sigma_{\rm obs}=\sigma_\varepsilon^2\mathbf I$ is the observation-noise covariance in normalized target units, and $\epsilon_{\rm jit}$ is numerical jitter.
The conditioning-noise draw
$\bm\epsilon^{(m)}\sim\mathcal N(\mathbf 0,\bm\Sigma_{\rm draw})$
uses $\bm\Sigma_{\rm draw}=\bm\Sigma_{\rm fit}$.
Let $\tilde{\mathbf f}^{(m)}(\mathbf Z_{\mathcal D_j})$ collect the prior-function values at the training inputs.
The corresponding approximate posterior function sample is
\begin{align}
\mathbf r^{(m)}&=\mathbf y-\tilde{\mathbf f}^{(m)}(\mathbf Z_{\mathcal D_j})-\bm\epsilon^{(m)},\nonumber\\
\bm\beta^{(m)}&=(\mathbf K_{\mathcal D_j}+\bm\Sigma_{\rm fit})^{-1}\mathbf r^{(m)},\nonumber\\
f^{(m)}(\mathbf z)&\approx\tilde f^{(m)}(\mathbf z)
  +\mathbf k_z^\top\bm\beta^{(m)}.
\end{align}
No additional observation noise is added to the posterior function samples.
The remaining GP quantities are defined in Section~\ref{subsec:gp_model}.
Exact GP inference and finite-RFF sampling use the same normalization, with predictions transformed back to physical units before rollout.
The numerical settings are provided in Table~\ref{tab:core_parameters}(a) and Appendix~\ref{app:repro}.

The RFF representation approximates only the prior-function draw, while the conditioning correction uses the original kernel and training data.
Thus, the evaluation cost still depends on the number of training samples, but no rollout queries are added to the conditioning set.
The resulting posterior covariance approximation error is assessed in Section~\ref{subsec:analysis}.

When risk is activated, the $M|\mathcal A_\mu|\le KM$ posterior-world rollouts are batched across candidates and worlds on the GPU, and losses are aggregated across worlds for each candidate. Otherwise, no posterior-world rollouts are required for weighting.

\subsubsection{Reference-guided navigation cost}
\label{subsec:nav_cost_impl}
For each sampled control sequence $\mathbf U_i=(\mathbf u_{i,0},\ldots,\mathbf u_{i,H-1})$, we define the navigation cost along its posterior-mean
trajectory as
\begin{equation}
\begin{aligned}
J_{\rm nav}(\mathbf U_i)&=q_c E_c(\mathbf U_i)+q_\psi E_\psi(\mathbf U_i)\\
&+q_v E_v(\mathbf U_i)+q_u E_u(\mathbf U_i)-q_p dC(\mathbf U_i),
\end{aligned}
\label{eq:general_nav_cost}
\end{equation}
where the terms $E_c$ and $E_\psi$ penalize cross-track and heading errors relative to the reference, respectively.
$E_v$ penalizes speed-limit violations, and $E_u$ penalizes control effort.
The progress term $dC$ rewards advancement along the reference or reduction in remaining goal distance near goal entry, inspired by model predictive contouring control~\cite{MPCC_cdc2010,MPCC_quadrotor_romero2022model}.

Path tracking and progress evaluation use the rear-axle point $(X-l_r\cos\psi,Y-l_r\sin\psi)$, whereas goal evaluation uses the CG.
Let $s(\mathbf x)$ denote the arc-length coordinate of the rear-axle point projected onto the reference path, $s_h(\mathbf U_i)$ its value for candidate $i$ at prediction step $h$, $s_0$ its current value, and $L_e$ the arc-length coordinate at which the corresponding CG reference first enters the goal region.

We use two progress modes: route-following mode and terminal mode.
The mode is selected once per planning call, with terminal mode activated if the warm-start rollout reaches $L_e$.
In terminal mode, $dC(\mathbf U_i)=D(\mathbf x_0)-D(\mathbf x_{i,h^\star})$.
Otherwise, $dC(\mathbf U_i)=s_{h^\star}(\mathbf U_i)-s_0$.
Here, $D(\mathbf x)$ is zero inside the goal region and
$\max\{L_e-s(\mathbf x),e_{\rm goal}(\mathbf x)\}$ otherwise.
The term
$e_{\rm goal}(\mathbf x)=\max\{0,\|(X,Y)-\mathbf p_{\rm goal}\|-r_{\rm goal}\}$
denotes the distance to the goal region with center $\mathbf p_{\rm goal}$ and radius $r_{\rm goal}$.

All coefficients $q_c,q_\psi,q_v,q_u,q_p$ are nonnegative.
The four penalty terms are defined as
\begin{align}
E_c(\mathbf U_i)&=\sum_{h=1}^{h^\star}e_{c,h}^2,\\
E_\psi(\mathbf U_i)&=\sum_{h=1}^{h^\star}(1-\cos e_{\psi,h}),\\
E_v(\mathbf U_i)&=\sum_{h=1}^{h^\star}[v_{g,h}-v_{\rm lim}]_+^2,\\
E_u(\mathbf U_i)&=\sum_{h=1}^{h^\star}\|\mathbf u_{i,h-1}\|_2^2,
\end{align}
where $e_{c,h}$ is the signed cross-track error, $e_{\psi,h}$ is the heading error relative to the reference tangent, $v_{g,h}=\sqrt{v_{x,h}^2+v_{y,h}^2}$ is vehicle speed, and $v_{\rm lim}$ is the speed limit.

\section{Experimental Setup}
\label{sec:experiment_setup}

Closed-loop motion is simulated in Verti-Bench/Project Chrono~\cite{serban2019chronovehicle,xu2025vertibench} using a multibody High Mobility Multipurpose Wheeled Vehicle  model with suspension, powertrain, and rigid-tire contact dynamics, predefined terrain maps, and manually designed obstacle layouts.
Unlike the reduced-order prediction model in~\eqref{eq:kinematics}, the simulation plant explicitly models these physical effects, allowing the controller to be evaluated under terrain-dependent model mismatch.
The maps provide terrain geometry, local gravity projections, and semantic labels.
The navigation experiments use homogeneous dirt, grass, and concrete terrain maps, with a specified start--goal pair for each evaluated scenario. The rigid terrains use nonsmooth contact, with higher relief on Grass than on Dirt and Concrete.
Each scenario has a fixed, forward-only global reference generated by Hybrid A*~\cite{dolgov2008hybrid}. This reference is shared across controllers, while the local navigation cost follows a guided-MPPI structure~\cite{yang2025hybridmppi} for the proposed coherent and stepwise-independent sampling comparison.
Simulation and planning are performed in a Docker-based Verti-Bench/Chrono environment.
Controller runtime was measured on an NVIDIA GeForce RTX 2080 Ti.

\subsection{Vehicle Model and GP Configuration}
\label{subsec:experiment_vehicle_model}

For the experiments, separate residual GPs and datasets are maintained for each terrain class (dirt, grass, and concrete), with the terrain label at the vehicle position selecting the corresponding model for both residual updates and prediction.
The lateral residual GP uses an automatic relevance determination (ARD) RBF kernel, whereas the longitudinal and yaw-rate residual GPs use isotropic RBF kernels (Table~\ref{tab:core_parameters}(a)).
GP inputs are standardized and targets scaled without centering using fixed offline statistics (Appendix~\ref{app:repro}).
For coherent GP posterior-function sampling (COH) and stepwise-independent GP residual sampling at each prediction step (IND), each scalar GP retains at most 256 observations via reservoir sampling.
At episode start, the first prediction step uses only the nominal model and the first measured transition is excluded from learning because $\chi_0$ is unavailable.

\begin{table*}[!t]
\centering
\footnotesize
\caption{{GP hyperparameters, proposed-controller settings, and baseline configurations.}}
\label{tab:core_parameters}

\setlength{\tabcolsep}{6pt}
\begin{tabular*}{\textwidth}{@{\extracolsep{\fill}}lllcc@{}}
\toprule
\multicolumn{5}{c}{\textbf{(a) GP hyperparameters and target scaling}}\\
\midrule
Residual component & Kernel & Lengthscales & ${\sigma_\varepsilon}$ & Target scale $s_j^{\rm out}$ \\
\midrule
$\Delta v_x$ & isotropic RBF & $6.0$ & $0.5$ & $0.2288$ \\
$\Delta v_y$ & ARD RBF & $(1.5,1.5,1.5,4,4,4)$ & $0.5$ & $0.2175$ \\
$\Delta r$ & isotropic RBF & $6.0$ & $0.8$ & $0.0849$ \\
\bottomrule
\end{tabular*}

\vspace{0.35em}

\setlength{\tabcolsep}{6pt}
\renewcommand{\arraystretch}{1.08}

\begin{tabular*}{\textwidth}{@{\extracolsep{\fill}}llll@{}}
\toprule
\multicolumn{4}{c}{\textbf{(b) {Proposed-controller and evaluation settings}}}\\
\midrule
Parameter & Value & Parameter & Value \\
\midrule
Control interval $\Delta t_c$ & $0.1$ s
& Prediction horizon $H$ & $20$ steps \\

Sampled control sequences $K$ & $32$
& Action bounds $(u_p,u_s)$ & $[-1,1]^2$ \\

Input-noise s.d.\ $(\sigma_{u_p},\sigma_{u_s})$ & $(0.10,\,0.30)$
& AR(1) coefficient $\rho_u$ & $0.9$ \\

RFF features per scalar GP $F$ & $256$
& Posterior worlds $M$ & $64$ \\

Goal radius & $1.0$ m
& Timeout budget & $300$ steps (30~s) \\
\bottomrule
\end{tabular*}

\vspace{0.35em}

\setlength{\tabcolsep}{5pt}
\begin{tabular}{@{}p{2.35cm}p{4.75cm}p{4.75cm}p{5.15cm}@{}}
\toprule
\multicolumn{4}{c}{\textbf{(c) Method-specific controller settings}}\\
\midrule
Method & Uncertainty propagation & Risk / selection rule & Key settings \\
\midrule
COH (proposed)
& Persistent GP posterior-function samples across the prediction horizon
& Trajectory-level clearance loss aggregated by {expected maximum shortfall (EXP)} or CVaR within the common clearance-prioritized controller
& Coherent sampling with finite-feature posterior approximation, $M=64$ posterior worlds \\
\addlinespace[2.5pt]
IND (comparison)
& {Independent draws from the finite-RFF posterior marginals}
& Same clearance-prioritized controller architecture as COH
& {Independent across time steps and candidates} \\
\addlinespace[2.5pt]
GP-variance
& Local GP marginal variance
& Variance-based clearance surrogate
& $\lambda=8$, $\eta=37.2$ \\
\addlinespace[2.5pt]
Trivedi~\cite{trivedi2025gpcc}
& Gaussian state-uncertainty propagation associated with GP residual dynamics
& Gaussian-envelope tightening for predicted constraint violations
& {tightening tolerance $0.01$}, tightening weight $8$, $\lambda=8$ \\
\addlinespace[2.5pt]
Edma~\cite{edma2025gpramppi}
& GP disturbance mean and variance
& Risk-aware MPPI with method-native processing
& $\lambda=1$, risk-aware MPPI weights $A=B=0.5$ \\
\bottomrule
\end{tabular}

\end{table*}

\subsection{Controller comparisons}
\label{subsec:controller_comparisons}
First, we compare the proposed controller against alternative uncertainty-aware MPPI architectures. These benchmark adaptations are not exact reproductions of the cited methods and retain method-specific uncertainty representations, candidate generation, and action-selection rules:
\begin{itemize}
    \item GP-variance: It approximates uncertainty-related clearance risk using local GP marginal variance rather than coherent posterior-function rollouts.
    \item Trivedi~\cite{trivedi2025gpcc}: It propagates Gaussian state uncertainty associated with GP residual dynamics and uses a Gaussian-envelope tightening mechanism to discourage predicted constraint violations. The benchmark implementation uses Gaussian candidates rather than COH/IND posterior-function worlds, and retains its own selection and fallback rules.
    \item Edma~\cite{edma2025gpramppi}: This approach uses a GP to estimate input-dependent disturbances and supplies their predicted mean and variance to risk-aware MPPI. This has method-specific control exploration and processing choices, including independent steering perturbations and Savitzky--Golay smoothing. It also retains its own speed-reference and collision-cost definitions rather than inheriting the additional benchmark-specific speed penalty or preferred-margin gate of the proposed controller.
\end{itemize}

Second, we compare COH with IND, where both methods use the same controller architecture, navigation objective, action-selection procedure, control parameters, GP learning protocol, and hyperparameters.
In matched planning contexts, IND draws residual values independently across prediction steps and candidate trajectories from the one-point marginals of the same finite-RFF posterior used by COH. Thus, the two schemes share GP data and one-point posterior marginals but differ in temporal and cross-candidate sampling dependence.
The former changes trajectory-level risk, while the latter affects finite-sample risk comparisons across candidates. Online datasets may diverge after different actions are executed.
The ablation therefore evaluates their combined effect on control performance, with further numerical analysis in Sections~\ref{subsec:result_numerical} and ~\ref{subsec:analysis}.

\subsection{Evaluation metrics and controller tuning}
\label{sec:tuning}
GP hyperparameters (Table~\ref{tab:core_parameters}(a)) were first calibrated using prequential predictive likelihood, and were then fixed and shared by all GP-based methods.
Controller-specific parameters were tuned on development maps using three random seeds. The control interval, horizon, and number of candidate sequences follow the common planning configuration in Table~\ref{tab:core_parameters}(b), whereas baseline-specific exploration, risk, and selection settings are given in Table~\ref{tab:core_parameters}(c).

The proposed COH and IND controllers are evaluated under expected maximum shortfall (EXP, $\alpha=0$) and CVaR ($\alpha=0.90$), with preferred margins $d_{\rm safe}=0.3$~m and $0$~m, respectively. The configurations differ in $\alpha$, $d_{\rm safe}$, and $\lambda$ (Appendix~\ref{app:repro}) and were tuned separately.
Thus, they do not constitute a controlled comparison of risk measures.
The reference speed limit in the proposed navigation cost is $v_{\rm lim}=8.0$~m/s, with $q_c=0.27$, $q_\psi=7.4$, $q_p=15.9$, $q_v=12$, and $q_u=0.04$.
Within each risk configuration, COH and IND use matched controller settings and paired scenario and seed identities. All controllers share navigation tasks and outcome criteria, while external baselines retain their method-specific settings.
Additional experiments include
a decision-level comparison over ten layouts, and a fixed-state sensitivity analysis varying the number of posterior samples $M\in\{32,64,128,256\}$.

Further details on the vehicle model and reference path planner are documented in Appendix~\ref{app:repro}.

\subsection{Outcomes and measurement conventions}
\label{subsec:experiment_outcomes}

{The primary task-level outcome is successful navigation}: the simulated vehicle must enter the specified planar goal region without collision with obstacles.
Other terminal outcomes are No Collision-Free Candidate (NCC), permanent stop, collision, and timeout. NCC means that the controller could not find a collision-free continuation among the sequences it evaluated. This does not establish that no feasible trajectory exists.
Timeout denotes failure to reach the goal within the applicable transition budget.
A permanent stop is recorded when the vehicle fails to attain the prescribed minimum-motion speed or ends with sustained low-speed motion without recovery. Temporary stops are not counted.
Mutually exclusive outcomes are assigned in the order NCC, collision, successful navigation, permanent stop, and timeout.
The speed thresholds and persistence criterion are specified in Appendix~\ref{app:repro}.

A collision is recorded when the modeled planar vehicle and obstacle footprints intersect. The vehicle footprint is a $4.300$~m by $2.398$~m rectangle centered $0.0242$~m behind the CG. Here, the evaluated obstacles are represented as virtual geometric collision regions.
A trial is classified as unsuccessful from its first recorded collision, even when diagnostic trajectory logging continues afterward.
Signed clearance measures separation or penetration. The preferred margin $d_{\rm safe}$ is a planning objective rather than the collision boundary.
{The evaluation reports navigation success rates, terminal failure distributions, goal-reaching times for successful runs, and controller runtime. Representative cases and decision-level diagnostics additionally examine obstacle clearance, estimated risk, MPPI weights, and applied controls.}
These metrics distinguish collision avoidance from liveness: a controller that stops permanently may avoid collision without completing the task.
{Controller runtime includes online GP updates and MPPI planning.}
Controller timing is reported in Section~\ref{subsec:main-result}, while numerical sensitivity and covariance-fidelity diagnostics are discussed in Section~\ref{subsec:analysis}.

\section{Results and Discussion}
\label{sec:results_and_discussion}

We first report the system-level navigation performance of the proposed controller with coherent sampling relative to independently configured risk-aware controllers.
We then compare coherent-sampling and independent-sampling approaches as an ablation using the same controller and parameters, followed by decision-level analyses of how predicted trajectory risk influences control.

\subsection{Overall obstacle-navigation performance}
\label{subsec:main-result}

{Table~\ref{tab:external_baseline_verification} compares the proposed controller using coherent GP posterior sampling under CVaR (COH--CVaR) and expected maximum shortfall (COH--EXP) with three independently configured baselines: GP-variance, Trivedi~\cite{trivedi2025gpcc}, and Edma~\cite{edma2025gpramppi}.
{The table reports success, mutually exclusive terminal failures, successful-episode completion times, and runtime.}
The comparison evaluates the entire risk-aware navigation framework, whereas the effect of replacing coherent sampling with independent GP sampling while retaining the same controller and parameters is evaluated separately in Section~\ref{subsec:coh_ind_ablation}.}

\subsubsection{{Overall navigation outcomes}}
The proposed COH controller achieves the {highest overall number of successful trials} under both reported risk configurations.
COH--CVaR {reaches the goal} in 130/180 trials (72.2\%), and COH--EXP in 125/180 (69.4\%), compared with 110/180 (61.1\%) for Trivedi, 81/180 (45.0\%) for GP-variance, and 73/180 (40.6\%) for Edma.
Relative to the {strongest external baseline in number of successful trials}, Trivedi, COH--CVaR reaches the goal in 20 additional trials (11.1 percentage points).
{These results indicate} higher observed goal-reaching performance for the proposed controller on this benchmark, without isolating any single architectural component as the cause.

The terminal outcomes clarify how collision avoidance and continued progress contribute to the aggregate result. COH--CVaR records 2 collisions and 10 permanent stops, whereas COH--EXP records no collision but 19 permanent stops and 2 timeouts.
GP-variance likewise has no collision, yet ends with permanent stop in 76/180 trials and NCC in 23/180. In contrast, Trivedi and Edma have 27 and 78 collisions, respectively.
Thus, avoiding collision does not by itself indicate successful obstacle navigation: GP-variance frequently fails to complete the route, while Trivedi and Edma have substantially more collision outcomes.
The proposed controller achieves {more successful trials} while retaining a low collision count, although its 38 NCC terminations under CVaR show that identifying a collision-free continuation remains a substantial limitation.

\subsubsection{{Computational performance}}
The COH--CVaR and COH--EXP controllers achieve mean cycle times of $68.6\pm6.6$ and $69.5\pm8.1$~ms, respectively, with only $0.03\%$ and $0.01\%$ of cycles exceeding 100~ms. Both are faster than Edma but slower than GP-variance and Trivedi.
Successful-episode completion times are comparable to those of the faster external baselines (Table~\ref{tab:external_baseline_verification}).

\begin{table*}[!t]
\centering
\footnotesize
\caption{Overall navigation outcomes and controller runtime.}
\label{tab:external_baseline_verification}

\setlength{\tabcolsep}{5pt}
\renewcommand{\arraystretch}{1.08}

\begin{tabular}{@{}lccccc@{}}
\toprule
 & \multicolumn{3}{c}{Navigation outcomes}
 & \multicolumn{2}{c}{Controller runtime} \\
\cmidrule(lr){2-4}\cmidrule(lr){5-6}
Method
 & Success & Failure & {Completion time}
 & mean $\pm$ s.d. & $>100$ ms \\
 &  & $(N/S/C/T)$ & (s)
 & (ms) & (\% cycles) \\
\midrule
\rowcolor{cohrow}
\textbf{COH-CVaR} & \textbf{130/180 (72.2\%)} & 38/10/2/0
 & 18.2 $\pm$ 2.1 & {68.6 $\pm$ 6.6} & 0.03 \\
\rowcolor{cohrow}
\textbf{COH-EXP} & 125/180 (69.4\%) & 34/19/0/2
 & 18.1 $\pm$ 1.2 & 69.5 $\pm$ 8.1 & {0.01} \\
\midrule
GP-variance & 81/180 (45.0\%) & 23/76/0/0 & 18.8 $\pm$ 2.2 & \textbf{44.1 $\pm$ 5.9} & {0.0} \\
Trivedi~\cite{trivedi2025gpcc} & 110/180 (61.1\%) & 0/35/27/8 & \textbf{17.8 $\pm$ 1.4} & {45.3 $\pm$ 4.2} & {0.0} \\
Edma~\cite{edma2025gpramppi} & 73/180 (40.6\%) & 0/29/78/0
 & 24.5 $\pm$ 2.2 & {103.2 $\pm$ 19.9} & {86.3} \\
\bottomrule
\end{tabular}

\par\smallskip
\begin{minipage}{0.98\textwidth}
\footnotesize
Success denotes collision-free goal reaching within the time budget.
Failure categories are mutually exclusive: no collision-free candidate ($N$), permanent stop ($S$), collision ($C$), and timeout ($T$). Each controller is evaluated in 60 episodes per terrain (180 episodes in total).
{COH uses $M=64$ posterior-function samples in the reported evaluation.} CVaR uses $d_{\mathrm{safe}}=0$~m and EXP uses
$d_{\mathrm{safe}}=0.3$~m.
\end{minipage}
\end{table*}

\begin{figure*}[!ht]
\centering
\includegraphics[width=0.79\textwidth]{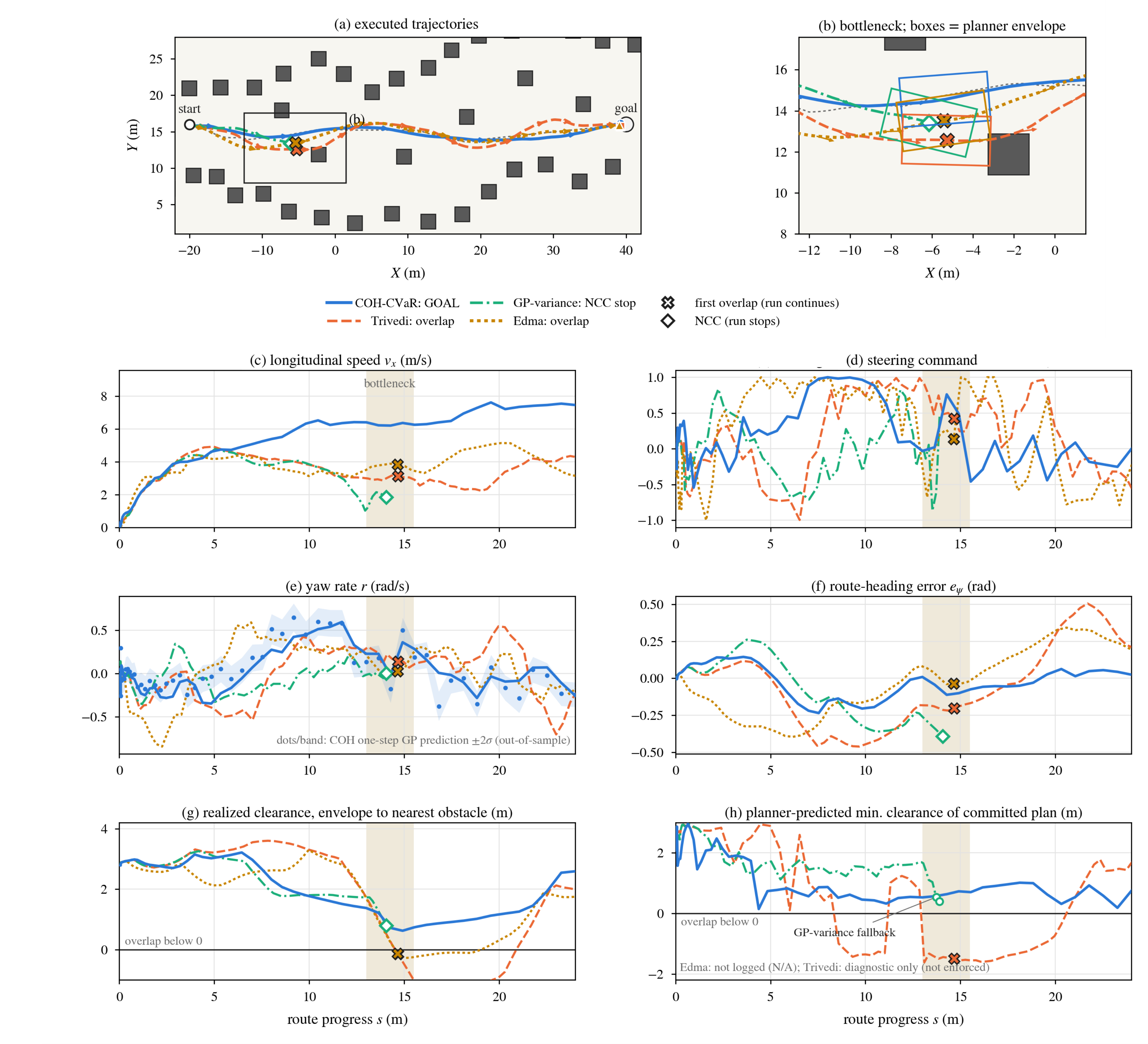}
\caption{Representative Grass-terrain obstacle-bottleneck run. (a) Executed trajectories and geometric obstacle layout, (b) enlargement of the bottleneck with the planner's vehicle footprints, (c)--(f) longitudinal velocity, normalized steering command, yaw rate, and route-heading error, (g) signed clearance of the executed vehicle footprint to the nearest obstacle, and (h) minimum clearance predicted for the committed plan. 
COH reaches the goal, GP-variance terminates with NCC, and Trivedi~\cite{trivedi2025gpcc} and Edma~\cite{edma2025gpramppi} exhibit collisions.
The collision marker denotes the first recorded collision, whereas NCC denotes termination without a collision-free candidate. In (h), Edma's predicted clearance was not logged and the Trivedi trace is diagnostic rather than an enforced constraint.
The example compares complete, independently configured controllers and is not a controlled ablation of GP posterior temporal dependence. Realized footprint clearance in (g) must not be conflated with the planner-predicted quantity in (h).}
\label{fig:grass_m014_controller_trajectories}
\end{figure*}

\begin{figure*}[!ht]
\centering
\includegraphics[width=0.79\textwidth]{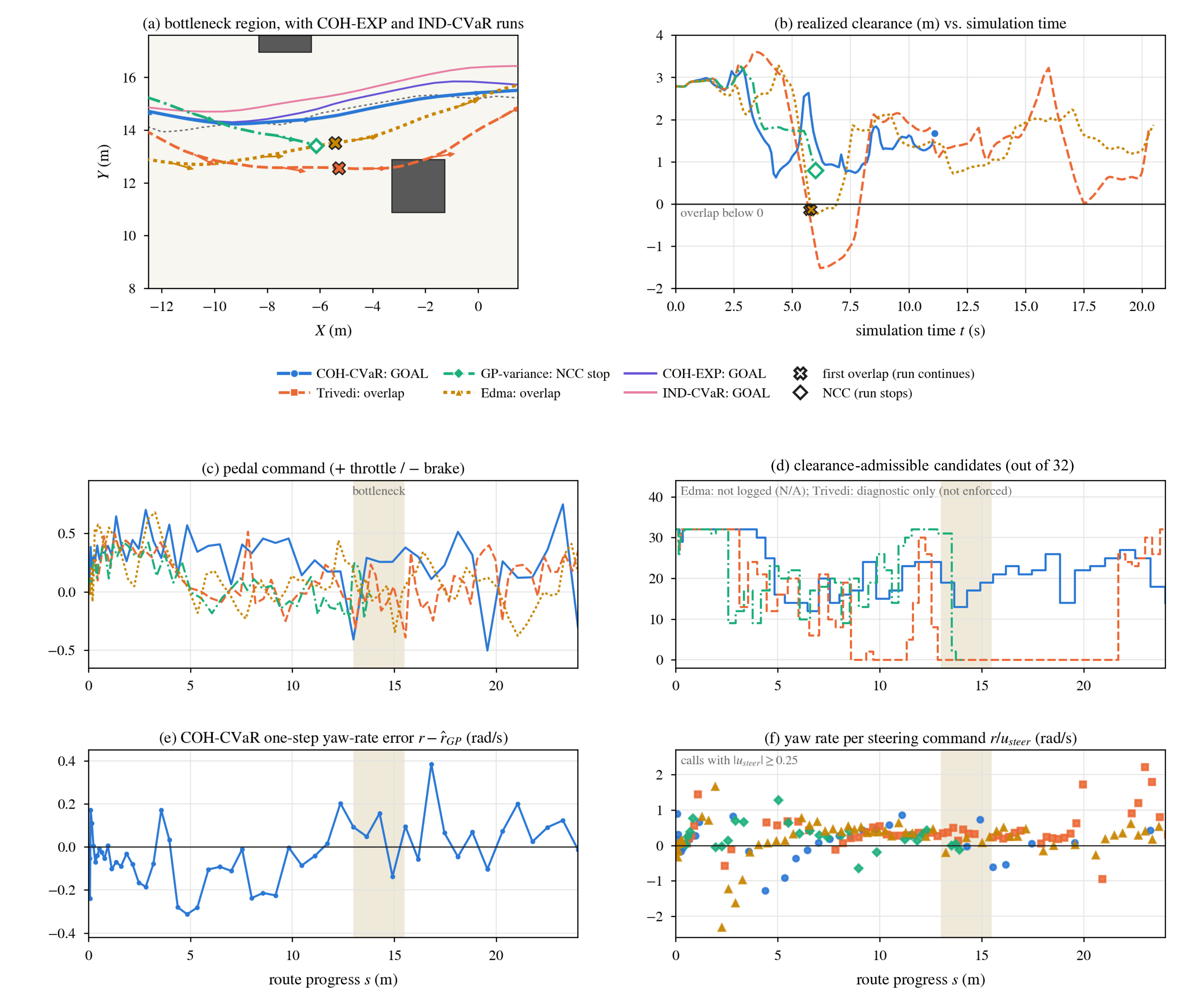}
\caption{Detailed representative obstacle-bottleneck case on Grass terrain.
(a) Executed trajectories near the bottleneck, including two additional COH realizations, COH-EXP, and IND. Crosses mark the first collision, after which diagnostic logging may continue, while diamonds mark NCC termination.
(b) Realized vehicle-footprint clearance versus simulation time.
(c) Normalized pedal command.
(d) Number of candidate sequences satisfying the
respective controller's predicted clearance criterion. The Trivedi candidate count is diagnostic rather than an enforced constraint, and Edma does not log this quantity.
(e) COH one-step GP yaw-rate prediction error.
(f) Measured yaw rate divided by normalized steering input for $|u_s|\geq0.25$.
In (c)--(f), the shaded interval $s\in[13,15.5]$~m indicates the bottleneck. Traces end at their last recorded sample. The controllers use their respective speed and clearance-margin configurations.}
\label{fig:grass_case_detailed}
\end{figure*}

\begin{table*}[!t]
\centering
\footnotesize
\caption{Terrain-specific navigation outcomes of the proposed controllers and independently configured baselines.}
\label{tab:stress_verification}
\setlength{\tabcolsep}{4.5pt}
\renewcommand{\arraystretch}{1.05}
\begin{tabular}{@{}lcccccc@{}}
\toprule
 & \multicolumn{2}{c}{Dirt} & \multicolumn{2}{c}{Grass} & \multicolumn{2}{c}{Concrete} \\
\cmidrule(lr){2-3}\cmidrule(lr){4-5}\cmidrule(lr){6-7}
Method & Success & Failure & Success & Failure & Success & Failure \\
 &  & $(N/S/C/T)$ &  & $(N/S/C/T)$ &  & $(N/S/C/T)$ \\
\midrule
\rowcolor{cohrow}
\textbf{COH--CVaR (proposed)} & \textbf{56/60 (93.3\%)} & 3/1/0/0 & \textbf{21/60 (35.0\%)} & 31/7/1/0 & 53/60 (88.3\%) & 4/2/1/0 \\
\rowcolor{cohrow}
\textbf{COH--EXP} & 52/60 (86.7\%) & 0/8/0/0 & 18/60 (30.0\%) & 32/8/0/2 & \textbf{55/60 (91.7\%)} & 2/3/0/0 \\
\midrule
GP-variance & 34/60 (56.7\%) & 0/26/0/0 & 11/60 (18.3\%) & 22/27/0/0 & 36/60 (60.0\%) & 1/23/0/0 \\
Trivedi~\cite{trivedi2025gpcc} & 48/60 (80.0\%) & 0/6/0/6 & 9/60 (15.0\%) & 0/24/25/2 & 53/60 (88.3\%) & 0/5/2/0 \\
Edma~\cite{edma2025gpramppi} & 10/60 (16.7\%) & 0/16/34/0 & 20/60 (33.3\%) & 0/2/38/0 & 43/60 (71.7\%) & 0/11/6/0 \\
\bottomrule
\end{tabular}
\par\smallskip
\begin{minipage}{0.98\textwidth}
\footnotesize
{Success and failure categories are defined in Table~\ref{tab:external_baseline_verification}. Each terrain has 60 episodes per controller, using the same evaluation episodes as Table~\ref{tab:external_baseline_verification}.}
\end{minipage}
\end{table*}

\subsubsection{{Terrain-specific performance}}
Table~\ref{tab:stress_verification} summarizes the COH--CVaR, COH--EXP, and external-baseline results by terrain.
COH--CVaR {reaches the goal successfully} in 56/60 Dirt trials, 21/60 Grass trials, and 53/60 Concrete trials.
It has the highest {goal-reaching count} on Dirt and Grass, whereas on Concrete, COH--EXP has the highest count (55/60) and COH--CVaR ties Trivedi (53/60).
Grass is the most challenging terrain for COH--CVaR and for GP-variance and Trivedi, but not for Edma, which {reaches the goal} more often on Grass (20/60) than on Dirt (10/60).
Consequently, the aggregate advantage of COH--CVaR does not imply a uniformly large improvement for every terrain and baseline.

The Grass failure breakdown also distinguishes the limitations of the controller implementations. COH--CVaR records 31 NCC terminations, 7 permanent stops, and one collision in its 39 unsuccessful Grass trials.
GP-variance records 22 NCC and 27 permanent stops without collisions, whereas Trivedi and Edma record 25 and 38 collisions, respectively.
Thus, the low Grass success counts arise from different recorded outcomes: failure to find a collision-free continuation or maintain progress for COH--CVaR and GP-variance, versus frequent collision for Trivedi and Edma.

\subsubsection{{Representative obstacle-bottleneck case}}
Fig.~\ref{fig:grass_m014_controller_trajectories} presents an illustrative case from the {Grass-terrain evaluation episodes}.
The case was selected from 40 eligible terrain--layout--seed combinations, favoring reproducible COH success and interpretable failures of multiple external controllers at a common obstacle bottleneck.
In this example, COH negotiates the bottleneck and reaches the goal while maintaining positive realized vehicle footprint clearance.
GP-variance terminates with NCC despite remaining collision-free, whereas the Trivedi-based and Edma-based controllers encounter collisions.
The accompanying motion and clearance histories illustrate two distinct limitations of obstacle avoidance: failure to maintain collision-free progress and continued motion into an obstacle.

Fig.~\ref{fig:grass_case_detailed} provides additional diagnostics for this bottleneck.
The minimum realized clearances of Trivedi and Edma
are $-1.52$~m and $-0.27$~m, respectively {(Fig.~\ref{fig:grass_case_detailed}(b)).}
The proposed COH--CVaR controller briefly applies a braking
command before entering the bottleneck ($s=13$--$15.5$~m),
maintains nonnegative clearance while traversing it,
and returns to positive throttle afterward (Fig.~\ref{fig:grass_case_detailed}(c)).
The recorded candidate availability and clearance histories help explain the contrasting outcomes.
Importantly, COH maintains at least 12 of the 32 sampled control sequences in its logged clearance-admissible candidate set (Fig.~\ref{fig:grass_case_detailed}(d)).
In contrast, the corresponding candidate count for GP-variance drops to zero near $s=13.7$~m, followed by NCC termination despite a positive realized obstacle clearance of $0.79$~m.
  The additional dynamics diagnostics help interpret this successful traversal.
Fig.~\ref{fig:grass_case_detailed}(e) shows no pronounced increase in the one-step yaw-rate prediction error within the bottleneck region, indicating that the maneuver does not coincide with an obvious breakdown of the learned yaw-rate prediction. Moreover, the measured yaw-rate responses relative to steering input overlap across controllers in Fig.~\ref{fig:grass_case_detailed}(f), providing no clear evidence that the different outcomes arise from a substantially different steering response.

\subsection{Coherent versus stepwise-independent GP propagation}
\label{subsec:results_stress}
\label{subsec:coh_ind_ablation}

\begin{table*}[!t]
\centering
\footnotesize
\caption{Ablation of GP uncertainty propagation with matched
controller settings: navigation success outcomes.}
\label{tab:coh_ind_ablation_proposed}
\setlength{\tabcolsep}{8pt}
\renewcommand{\arraystretch}{1.05}
\begin{tabular}{@{}llcccc@{}}
\toprule
Risk configuration & GP propagation & Dirt & Grass & Concrete & Overall \\
 & &  &  &  &  \\
\midrule
\rowcolor{cohrow}
CVaR & \textbf{COH} & \textbf{56/60 (93.3\%)} & \textbf{21/60 (35.0\%)} & \textbf{53/60 (88.3\%)} & \textbf{130/180 (72.2\%)} \\
 & IND & 53/60 (88.3\%) & 17/60 (28.3\%) & 48/60 (80.0\%) & 118/180 (65.6\%) \\
\addlinespace[2pt]
\midrule
\rowcolor{cohrow}
EXP & \textbf{COH} & \textbf{52/60 (86.7\%)} & \textbf{18/60 (30.0\%)} & \textbf{55/60 (91.7\%)} & \textbf{125/180 (69.4\%)} \\
 & IND & \textbf{52/60 (86.7\%)} & 17/60 (28.3\%) & 54/60 (90.0\%) & 123/180 (68.3\%) \\
\bottomrule
\end{tabular}
\par\smallskip
\begin{minipage}{0.98\textwidth}
\footnotesize
COH and IND use the same controller architecture, navigation objective, GP learning protocol, and controller parameters within each risk configuration, with paired scenario and seed identifiers. CVaR ($\alpha=0.90$) uses $d_{\mathrm{safe}}=0$~m and EXP ($\alpha=0$) uses $d_{\mathrm{safe}}=0.3$~m. The COH counts are drawn from the {same evaluation episodes summarized in Table~\ref{tab:external_baseline_verification}}, not from additional episodes.
\end{minipage}
\end{table*}

Table~\ref{tab:coh_ind_ablation_proposed} compares COH with stepwise-independent GP sampling (IND) using the same controller architecture, navigation objective, controller parameters, GP learning protocol, and paired scenario and seed identifiers within each risk configuration.
Under CVaR, COH succeeds in 130/180 trials versus 118/180 for IND, whereas under EXP, the counts are 125/180 and 123/180.
These results evaluate the effect of changing the uncertainty-propagation implementation while keeping the other controller settings matched, rather than comparing separately tuned controller architectures.

The CVaR improvement occurs on all three terrains: COH has 3 {additional successful trials} on Dirt (56 versus 53), 4 on Grass (21 versus 17), and 5 on Concrete (53 versus 48).
Across all terrains, the 12 {additional successful trials} coincide with 13 fewer NCC terminations (38 versus 51), while the two methods record the same number of collisions (2) and similar permanent-stop counts (10 versus 9).
The outcome changes are therefore associated primarily with fewer NCC terminations in the evaluated CVaR configuration.

The improvement under EXP is smaller: COH and IND both succeed in 52/60 Dirt trials, while COH records one additional successful outcome on Grass and one on Concrete.
COH has three more NCC terminations than IND (34 versus 31), but four fewer permanent stops (19 versus 23).
Accordingly, the modest improvement in overall success count under EXP has a different failure-outcome pattern from that under CVaR.

\begin{figure*}[!ht]
\centering
\includegraphics[width=0.95\textwidth]{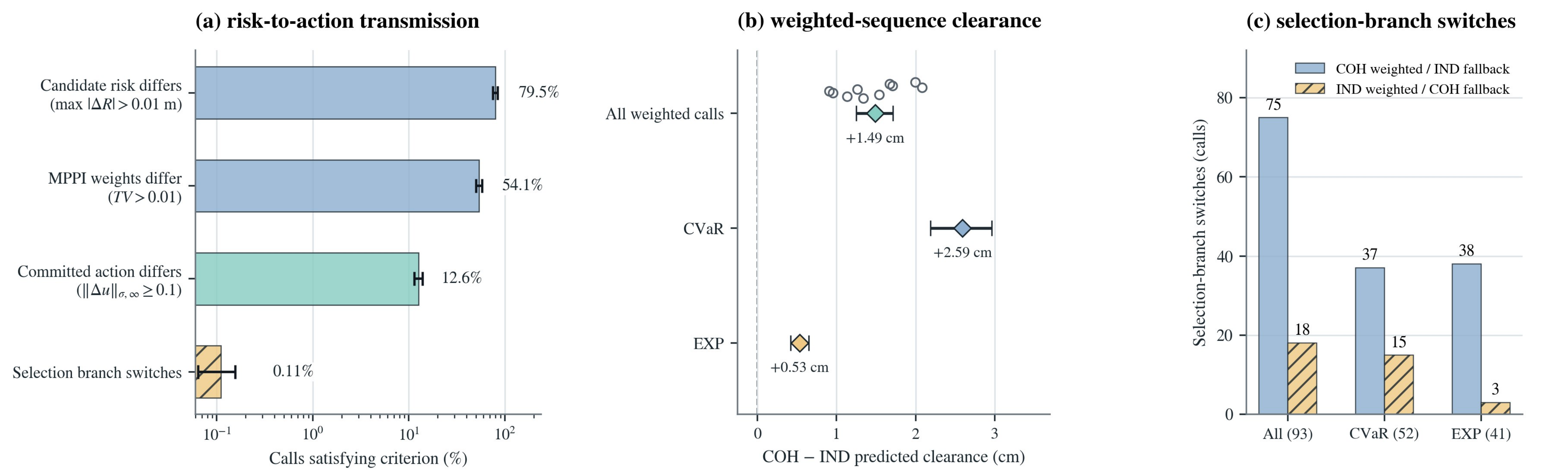}
\caption{COH--IND risk-to-action comparisons over ten obstacle layouts. (a) Fractions of matched planning calls with a difference in candidate risk, MPPI weights, committed normalized action, or {action-selection branch, using the thresholds} indicated in the panel ($n=83{,}634$ for risk, weights, and branch, and $n=83{,}480$ for action). (b) COH-minus-IND predicted minimum clearance of {the MPPI-averaged control sequence, summarized by layout means} and layout-clustered 95\% intervals ($82{,}728$ calls). (c) {Action-selection-branch switches: MPPI-averaged sequence selected under one method and fallback selected under the other} (93 calls). EXP denotes expected maximum shortfall and CVaR denotes CVaR$_{0.90}$.}
\label{fig:risk_to_action_summary}
\end{figure*}

\subsection{From trajectory risk to executed control}
\label{subsec:result_numerical}

We investigate whether GP uncertainty propagation affects not only predicted trajectory risk but also the selected control inputs.
Fig.~\ref{fig:risk_to_action_summary} compares COH and IND using recorded planning contexts across ten obstacle layouts.
For each comparison, the vehicle state, GP training data, candidate sequences, navigation costs, and action-selection rules are fixed.
Only temporal and cross-candidate sampling dependence differs, allowing us to trace its effects from trajectory risk to the selected action.
\subsubsection{{Risk, weight, and input differences}}
Fig.~\ref{fig:risk_to_action_summary}(a) shows different candidate-risk estimates in 79.5\% of 83,634 planning calls, using a maximum absolute risk-difference threshold of $0.01$~m.
These differences also affect MPPI weights: 54.1\% of calls exhibit a total-variation difference greater than $0.01$.
In 12.6\% of 83,480 committed-action comparisons, the control-input difference meets $\|\Delta\mathbf u\|_{\sigma,\infty}\geq0.1$ (Fig.~\ref{fig:risk_to_action_summary}(a)).
Here, $\Delta\mathbf u=\mathbf u^{\rm COH}-\mathbf u^{\rm IND}$ is the difference between committed first inputs, and $\|\Delta\mathbf u\|_{\sigma,\infty} =\max\{|\Delta u_p|/\sigma_{u_p}, |\Delta u_s|/\sigma_{u_s}\}$, where $\sigma_{u_p}$ and $\sigma_{u_s}$ are the input-perturbation standard deviations
(Table~\ref{tab:core_parameters}(b)).
The threshold denotes a difference of at least one-tenth of the corresponding standard deviation in either channel.
Calls where both methods terminate with NCC are excluded.

\subsubsection{{Predicted clearance and action selection}}
Fig.~\ref{fig:risk_to_action_summary}(b) further shows that COH produces control sequences with higher predicted minimum obstacle clearance after MPPI importance weighting.
The layout-averaged COH-minus-IND difference is $+1.49$~cm across the evaluated calls, increasing to $+2.59$~cm under CVaR, compared with $+0.53$~cm under EXP.
All ten layout-level mean differences are positive.
Thus, coherent GP sampling tends to produce MPPI-averaged control sequences with greater predicted obstacle clearance in the evaluated planning contexts, particularly under CVaR.
The effect also extends to the final action-selection procedure, as shown in Fig.~\ref{fig:risk_to_action_summary}(c).
Among 93 planning calls in which COH and IND take different selection branches, COH accepts the MPPI-averaged control sequence while IND selects a fallback in 75 cases, whereas the reverse occurs in 18 cases.
Both methods use the same posterior-mean clearance checks and fallback rules.
Different MPPI-averaged control sequences can therefore lead to different acceptance or fallback decisions.

\subsubsection{{Temporal versus cross-candidate dependence}}
To isolate temporal dependence from cross-candidate sampling effects, we additionally evaluate IND-RFF, which uses the same finite-RFF posterior marginals as COH and IND.
Like COH, IND-RFF shares worlds across candidates at each prediction step, but like IND, it resamples independently across prediction steps.
To account for variability due to finite posterior sampling, we report excess distances, defined as between-method distances minus within-method sampling variation.
Across 72 selected contexts (16 ensembles per method, $M=64$), COH--IND-RFF and COH--IND yielded similar excess weight TV (0.042 vs.\ 0.041) and noise-normalized action distance (0.048 vs.\ 0.048).
The excess distances between IND-RFF and IND were negligible ($-0.0002$ for weight TV and $-0.0001$ for action distance).
This pattern persisted in 186 discrepancy-enriched calls (all 93 recorded branch switches and 93 sampled large-action-difference calls): COH--IND-RFF yielded 0.137/0.33 (excess weight TV/action
distance), versus 0.0007/0.0015 for IND-RFF--IND.
Among branch-switch calls, COH's estimated weighted-sequence selection probability exceeded IND-RFF's by more than $0.25$ in 70 cases, versus eight in the reverse direction.
These selected-context results support within-horizon dependence as the main source of decision differences.

\subsubsection{{Implications for closed-loop navigation}}
Together, these analyses show that posterior sampling dependence affects MPPI weighting and the selected control inputs.
Proposition~1 explains how candidate-relative risk differences modify MPPI weights, even when the highest-weight candidate remains unchanged.
In the paired closed-loop trials underlying Table~\ref{tab:coh_ind_ablation_proposed}, COH alone reached the goal in 22 of 180 CVaR cases, versus 10 for IND.
Inspection of recorded actions, trajectories, and candidate availability showed that early control differences preceded trajectory separation and subsequent changes in candidate availability.

\subsection{Numerical sensitivity of the recorded decision}
\label{subsec:analysis}

To examine sensitivity to finite posterior sampling, we replay a fixed planning context using 16 independently generated sampling ensembles per propagation scheme for each $M\in\{32,64,128,256\}$.
Each ensemble provides the posterior samples for one repeat of risk evaluation and action selection.
The random-feature basis is held fixed at $F=256$, with $\eta=18.6$.

The upper part of Table~\ref{tab:track_n_numerical} shows that the mean COH-minus-IND normalized steering difference is positive at all four sample counts.
At $M=128$ and $M=256$, all 16 ensemble contrasts are positive.
At $M=256$, the mean difference is $+0.004904$, with a descriptive 95\% interval of $[+0.003954,+0.005854]$.
Although small in magnitude, the steering difference is consistent in sign at the larger tested sample counts.
The mean normalized pedal difference is negative at all four sample counts.
More notably, COH detects positive clearance shortfall in 14--16 of 16 ensembles at each $M$, whereas IND detects none.

A separate fixed-feature analysis measures the covariance approximation error introduced by the $F=256$ RFF representation.
The lower part of Table~\ref{tab:track_n_numerical} compares the resulting posterior covariance with the exact-kernel GP covariance at 184 frozen query events per residual component, including 16,836 distinct off-diagonal query pairs per component.
The full-covariance relative Frobenius errors are 11.26\%, 19.71\%, and 9.18\% for $\Delta v_x$, $\Delta v_y$, and $\Delta r$, respectively.
At the maximum-shortfall queries of the six saved COH rollouts with positive loss, the largest relative marginal-variance discrepancies are 13.21\%, 15.70\%, and 26.50\%, respectively.
These errors quantify the finite-RFF covariance approximation, not a one-point marginal mismatch between COH and IND.

\begin{table}[!t]
\centering\footnotesize
\caption{Finite-world committed-action variation and fixed-feature covariance-fidelity diagnostics.}
\label{tab:track_n_numerical}
\setlength{\tabcolsep}{2.2pt}
\begin{tabular}{@{}r r c r c c@{}}
\toprule
$M$ & Mean $\Delta u_s$ & $-/0/+$ & Mean $\Delta u_p$ & {$-/0/+$} & \shortstack{Risk+\\(COH/IND)} \\
\midrule
32 & 0.005646 & 2/2/12 & -0.001963 & {10/2/4} & 14/0 \\
64 & 0.003694 & 2/2/12 & -0.001349 & {12/2/2} & 14/0 \\
128 & 0.004737 & 0/0/16 & -0.001654 & {15/0/1} & 16/0 \\
256 & 0.004904 & 0/0/16 & -0.001642 & {16/0/0} & 16/0 \\
\bottomrule
\end{tabular}
\par\smallskip
\begin{tabular}{@{}l r r r r@{}}
\toprule
Residual & \shortstack{Full cov.\\error} & \shortstack{Off-diag.\\error} & \shortstack{Max. var.\\error} & \shortstack{Critical var.\\max.} \\
\midrule
$\Delta v_x$ & 11.26\% & 11.38\% & 20.23\% & 13.21\% \\
$\Delta v_y$ & 19.71\% & 20.20\% & 23.83\% & 15.70\% \\
$\Delta r$ & 9.18\% & 9.23\% & 26.50\% & 26.50\% \\
\bottomrule
\end{tabular}
\par\smallskip
\begin{minipage}{0.98\columnwidth}\footnotesize
Upper block: COH-minus-IND mean first-steering and normalized-pedal differences across 16 independently generated ensembles per scheme at each $M$, with signs ($-/0/+$) of the 16 contrasts and the number of risk-positive ensembles. {Risk+ denotes an ensemble with at least one positive sampled clearance shortfall. The descriptive $t_{15}$ interval in Section~\ref{subsec:analysis} uses $\mathrm{SE}=\sqrt{s_{\mathrm{COH}}^2/16+s_{\mathrm{IND}}^2/16}$, with sample standard deviations $s$.} Lower block: relative full-covariance and off-diagonal covariance errors, the maximum marginal-variance discrepancy over frozen query events, and {the maximum at the six COH queries identified in Section~\ref{subsec:analysis}}. Both blocks are diagnostic, not additional closed-loop verification trials.
\end{minipage}
\end{table}

\subsection{Discussion and evaluation scope}
\label{subsec:discussion}
{The baseline comparison illustrates the importance of assessing collision avoidance and navigation progress jointly. GP-variance frequently stops without reaching the goal, whereas Trivedi~\cite{trivedi2025gpcc} and Edma~\cite{edma2025gpramppi} exhibit more collisions.}
{The predominant limitation of COH--CVaR is NCC termination, with 31 of its 38 NCC outcomes on Grass. The higher relief of Grass may complicate dynamics prediction and the search for collision-free continuations.}
{The matched COH--IND comparison and decision-level analysis indicate that preserving posterior dependence affects not only predicted trajectory risk but also applied control inputs and closed-loop performance. The COH--IND success difference is larger under CVaR, but the separately tuned configurations do not constitute a controlled comparison of risk measures.}

{The evaluation is limited to high-fidelity simulation with known obstacle geometry. The measured controller runtime of $68.6\pm6.6$~ms supports computational feasibility at the 10-Hz control rate.}

\section{Conclusion}
\label{sec:conclusion}

This paper developed a risk-aware MPPI controller for off-road obstacle avoidance combining online terrain-conditioned GP residual learning, coherent posterior-function sampling, and trajectory-level clearance risk. {Candidate screening based on predicted obstacle clearance} restricts sampled risk evaluation to admitted candidates, while fallback selection and final posterior-mean collision checking address feasibility after MPPI weighting. In high-fidelity simulations, the proposed CVaR controller achieved collision-free goal reaching in 130/180 trials versus 110/180 for the strongest of three independently configured uncertainty-aware baselines, with two collisions and a mean computation time of 68.6 ms per cycle. Under matched settings, coherent sampling yielded 12 additional successes over stepwise-independent sampling under CVaR, accompanied by 13 fewer terminations without a collision-free candidate. The improvement under expected shortfall was smaller. Decision-level analyses linked propagation-dependent risk differences to MPPI weights and selected controls. Terminations without a collision-free candidate remain the predominant limitation. Future work will investigate real-vehicle validation under uncertain terrain dynamics and imperfect perception.

\appendices

\section{Proof and Additional Experimental Details}
\label{app:supplementary}

\subsection{Proof of Proposition~\ref{prop:weight}}
\label{app:weight_proof}

For the fixed candidate support $\mathcal E$, interpolate between the IND and COH risk estimates by defining $r_i(t)=\hat r_i^I+t\Delta_i^R$ for $t\in[0,1]$. Let
\[
w_i(t)=\frac{\exp[-(J_i+\eta r_i(t))/\lambda]}{\sum_{i'\in\mathcal E}\exp[-(J_{i'}+\eta r_{i'}(t))/\lambda]},
\]
so that $\mathbf w(0)=\mathbf w^I$ and $\mathbf w(1)=\mathbf w^C$. Differentiating gives
\begin{equation}
\dot w_i(t)=-\frac{\eta}{\lambda}w_i(t)\left(\Delta_i^R-\sum_{i'\in\mathcal E}w_{i'}(t)\Delta_{i'}^R\right).
\end{equation}
The values $\Delta_i^R$ lie in an interval of width $\Omega_R$. For a random variable $V$ supported on an interval of width $\Omega_R$, its mean absolute deviation satisfies $\E|V-\E V|\le\Omega_R/2$. Applying this inequality with probabilities $w_i(t)$ yields
\begin{align*}
\|\dot{\mathbf w}(t)\|_1
&=\frac{\eta}{\lambda}\sum_{i\in\mathcal E}w_i(t)
\left|\Delta_i^R-\sum_{i'\in\mathcal E}w_{i'}(t)\Delta_{i'}^R\right|\\
&\le\frac{\eta\Omega_R}{2\lambda}.
\end{align*}
Integrating from $t=0$ to $t=1$ and using the triangle inequality,
\begin{align*}
\operatorname{TV}(\mathbf w^C,\mathbf w^I)
&=\frac12\left\|\int_0^1\dot{\mathbf w}(t)\,dt\right\|_1\\
&\le\frac12\int_0^1\|\dot{\mathbf w}(t)\|_1\,dt\\
&\le\frac{\eta\Omega_R}{4\lambda}.
\end{align*}
The factor $1/4$ combines the factors $1/2$ in the TV definition and the mean-absolute-deviation bound.
Since TV is at most one, Proposition~\ref{prop:weight} follows.

For the MPPI-averaged control-sequence bound, set $a_i=w_i^C-w_i^I$. Because $\sum_i a_i=0$, its positive and negative parts both sum to $\operatorname{TV}(\mathbf w^C,\mathbf w^I)$. Hence $\sum_i a_i\mathbf U_i=\operatorname{TV}(\mathbf w^C,\mathbf w^I)(\mathbf V_+-\mathbf V_-)$, where $\mathbf V_\pm$ are convex combinations of the same candidates. Their distance is at most $D_U$ in any norm, {giving~\eqref{eq:weightbound}}. The weight-ratio identity and strict score-order condition follow directly from differences of the candidate scores.

\subsection{Illustration of feasibility-switching behavior}
\label{app:switching}
For an explicit construction of feasibility-induced switching, take scalar candidates $U_1=-1,U_2=1$, preferred clearance $d=1$, and mean minimum clearance $q(u)=d+u(u+1/2)$. Then both original candidates satisfy $q(U_i)\ge d$, while $q(u)>0$ for all $u\in[-1,1]$. With $J_1=0$, $J_2=a>0$, baseline risks $r_1=r_0+a/\eta$, $r_2=r_0$, $r_0>0$, and $\eta>0$, scores coincide and the aggregate is zero. Perturb only $r_1$ by $t$: then
\begin{equation}
w_1(t)=\frac{1}{1+e^{\eta t/\lambda}},\qquad
\tilde u(t)=\tanh\left(\frac{\eta t}{2\lambda}\right).
\end{equation}
For small positive $t$, $q({\tilde u(t)})>d$ so the aggregate passes the preferred-margin feasibility check. For small negative $t$, $-1/2<{\tilde u(t)}<0$ and $q({\tilde u(t)})<d$, so the deterministic risk-blind fallback chooses $U_1=-1$ because its navigation cost is smaller. The selected sequence consequently has distinct one-sided limits 0 and $-1$ even though the risk vector and pre-feasibility-check aggregate differences tend to zero. All inputs remain collision-free under the stipulated clearance function because $q(u)>0$. This rule-level example shows that switching between an aggregate and a distinct feasible candidate need not be continuous, even when posterior-risk perturbations are arbitrarily small.

\subsection{Model and Experiment Configuration}
\label{app:repro}

Table~\ref{tab:pending_repro_settings} summarizes the additional settings for COH and IND.

\begin{table}[!b]
\centering\footnotesize
\caption{{Detailed settings for COH and IND.}}
\label{tab:pending_repro_settings}
\setlength{\tabcolsep}{3pt}
\renewcommand{\arraystretch}{1.03}
\begin{tabular}{@{}p{0.36\columnwidth}p{0.28\columnwidth}p{0.30\columnwidth}@{}}
\toprule
Parameter & COH/IND CVaR & COH/IND EXP\\
\midrule
MPPI temperature $\lambda$ & {4} & {6}\\
Risk weight $\eta$ & {18.6} & {18.6}\\
Eligibility tolerance $\varepsilon$ & {$10^{-6}$~m} & {$10^{-6}$~m}\\
Risk aggregation $\alpha$ & $0.90$ & $0$ (EXP)\\
Preferred clearance $d_{\rm safe}$ & $0$~m & $0.3$~m\\
Posterior functions $M$ & $64$ & $64$\\
RFF features per GP $F$ & $256$ & $256$\\
$\bm\Sigma_{\rm draw}$ / jitter & \multicolumn{2}{@{}p{0.58\columnwidth}@{}}{  {$\bm\Sigma_{\rm draw}=\bm\Sigma_{\rm fit}$, $\epsilon_{\rm jit}$: first successful Cholesky jitter in $\{0,10^{-12},10^{-10},10^{-8}\}$ (note~(a))}}\\
GP input/target scaling & \multicolumn{2}{@{}p{0.58\columnwidth}@{}}{  {frozen offline, values in note~(b)}}\\
Action metric normalization & \multicolumn{2}{@{}p{0.58\columnwidth}@{}}{  {$(\sigma_{u_p},\sigma_{u_s})=(0.10,\,0.30)$}}\\
Progress-switch criterion $dC$ & \multicolumn{2}{@{}p{0.58\columnwidth}@{}}{  {terminal mode iff the warm-start rollout reaches $L_e$}}\\
Permanent stop criteria & \multicolumn{2}{@{}p{0.58\columnwidth}@{}}{  {speed $<0.3$~m/s for $\ge10$ calls until the last call, after first reaching $1.5$~m/s (Sec.~\ref{subsec:experiment_outcomes})}}\\
\bottomrule
\end{tabular}
\par\smallskip
(a) The jitter is scaled by the unit kernel signal variance.
Zero jitter is skipped for duplicate training inputs. \\
(b) For $\mathbf z=[v_x,v_y,r,u_p,u_s,\chi]$, the input normalization constants are $\bm\mu^{\rm in}=(4.649,0.0434,0.0468,0.2666,0.0611,0.2002)$ and $\mathbf s^{\rm in}=(3.712,0.1986,0.1382,0.1711,0.1208,0.1997)$.
Residual targets are scaled without centering using
$\mathbf s^{\rm out}=(0.2288,0.2175,0.0849)$.
These constants are shared across terrain classes. \\
\end{table}

\paragraph{Vehicle-model parameters}
The nominal model uses the loaded wheel-center spacing $L=3.2984$~m, nominal CG-to-rear-axle distance $l_r=1.6998$~m, measured equivalent steering limit $\delta_{\max}=0.36996$~rad, and $\tau_r=0.0361$~s and $\tau_v=0.0424$~s. Body-frame gravity projections $g_{bx}$ and $g_{by}$ follow local pitch and roll. The throttle/brake maps are $g_\pm(w)=a_{\pm,\max}(1-e^{-w/u_{\star,\pm}})/(1-e^{-1/u_{\star,\pm}})$ for $w\in[0,1]$, with $a_{+,\max}=6.85$~m/s$^2$, $u_{\star,+}=0.2566$, $a_{-,\max}=8.75$~m/s$^2$, and $u_{\star,-}=0.6441$. Brake deceleration is $b_{\rm eff}=\max(0,\min(g_-([-u_p]_+),\,v_x^{\rm free}/h_{\rm int}))$, where $v_x^{\rm free}=v_x+h_{\rm int}(g_+([u_p]_+)+rv_y+g_{bx})$. The nominal map uses ten explicit-Euler substeps of $h_{\rm int}=\Delta t_c/10$. Endpoint residuals are lifted over these substeps by a linear ramp for $v_x$ and coupled shooting for $r$ and $v_y$, matching the corrected endpoint exactly and integrating pose from the lifted velocities.

\paragraph{Reference-path construction}
Forward-only Hybrid A* uses exact 0.75-m arcs, curvatures $\{0,\pm(2R_{\min})^{-1},\pm R_{\min}^{-1}\}$ with $R_{\min}=L/\tan\delta_{\max}=8.505$~m, 0.25-m/5$^\circ$ state bins, and an analytic arc-plus-straight completion. Vehicle-footprint collision checks occur every 0.25~m with the preferred margin. The fixed path is resampled without smoothing and state projection uses a continuity-predicted route station.

\FloatBarrier

\section*{Acknowledgment}
Generative AI tools, including ChatGPT~\cite{openai_chatgpt} and Claude~\cite{anthropic_claude}, were used to assist with software implementation and language editing. The authors take full responsibility for the research and the content of the final manuscript.

\bibliographystyle{IEEEtran}
\bibliography{reference, genai_references}

\end{document}